\pdfoutput=1
\ifdefined\pdfinfoomitdate\pdfinfoomitdate=1\fi
\ifdefined\pdfsuppressptexinfo\pdfsuppressptexinfo=15\fi
\ifdefined\pdftrailerid\pdftrailerid{}\fi
\documentclass[letterpaper]{article}
\usepackage{aaai2027}
\usepackage[hyphens]{url}
\usepackage{graphicx}
\setkeys{Gin}{draft=false}
\usepackage{natbib}
\usepackage{caption}
\usepackage{booktabs}
\usepackage{multirow}
\usepackage{amsmath}
\usepackage{amssymb}

\newcommand{\closed}[1]{#1}

\usepackage{array}
\usepackage{algorithm}
\usepackage{algorithmic}
\usepackage{placeins}
\usepackage{listings}
\usepackage{xcolor}
\definecolor{codegray}{RGB}{247,247,247}
\newcommand{\sg}{\operatorname{sg}}
\newcommand{\JSD}{\operatorname{JSD}}
\lstdefinestyle{prompt}{
  basicstyle=\ttfamily\footnotesize,
  backgroundcolor=\color{codegray},
  frame=single,
  columns=fullflexible,
  breaklines=true,
  keepspaces=true,
  showstringspaces=false,
  aboveskip=4pt,
  belowskip=4pt
}
\title{VINTAGE: Reinforcing Omni-Modal Captioning with Verifiable Fine-Grained Caption Reward and Advantage-Guided Attention Calibration}

\author{
    Yuk Kwan CHONG\equalcontrib,
    Weihao Gao\equalcontrib,
    Qiao Jin\equalcontrib\\
    Zeyu Xie,
    Haorong Hong,
    Yuexian Zou\corresponding
}
\affiliations{
    School of Electronic and Computer Engineering, Peking University\\
    echochong@stu.pku.edu.cn, zouyx@pku.edu.cn
}

\begin{document}

\maketitle

\begin{abstract}

Real-world understanding, reasoning, and control require models to track fine-grained visual and auditory evidence as events unfold.
Omni-modal video captioning provides a natural interface, translating audiovisual streams into detailed text for downstream understanding and control.
Supervised fine-tuning instills detailed captioning patterns, but teacher-forced imitation introduces exposure bias, allowing errors to compound in long, dense captions.
Reinforcement learning enables on-policy optimization beyond imitation learning, but prevalent LLM-as-a-judge rewards reduce open-ended caption quality to a holistic scalar score with limited transparency and verifiability.
We propose Verifiable Caption Reward (VCR), which converts fine-grained audiovisual annotations into attribute-level multiple-choice questions (MCQs) spanning visual, auditory, temporal, and cross-modal evidence, and scores each caption by a frozen proxy LLM's answer accuracy.
Yet this sequence-level scalar reward does not directly supervise attention allocation across audiovisual and textual tokens.
We further propose Advantage-Guided Attention Calibration (AGC), which uses VCR-derived rollout advantages to calibrate attention patterns associated with audiovisual evidence preservation.
Using VCR and AGC, we train VINTAGE, a 3B omni-modal captioner that outperforms 7B and 30B open-source baselines across fine-grained captioning, caption-based QA, and audio-only reasoning, achieves the best open-source UGC-VideoCap audio score, and surpasses Gemini-3.0-Pro on VDC accuracy (+4.7 points) and Video-SALMONN2 missing-information error (-1.21).
Code will be released at
\mbox{\pdfstartlink attr {/Border [0 0 0]} user {/Subtype /Link /A << /S /URI /URI (https://github.com/echo-ikun/VINTAGE) >>}%
\url{https://github.com/echo-ikun/VINTAGE}\pdfendlink}.

\end{abstract}

\section{Introduction}

Real-world perception is inherently multisensory, requiring visual and auditory evidence to be jointly interpreted as events unfold~\cite{liu2023valor,qwen25omni}. Therefore, omni-modal video captioning provides a foundational bridge from continuous sensory streams to textual descriptions: detailed captions facilitate multimodal representation alignment, support downstream video understanding and generation~\cite{chen2024sharegpt4video}, and ultimately benefit embodied decision-making~\cite{zeng2026savnce}.

Despite substantial progress, many recent video captioners remain vision-centric, operating on visual frames without explicitly modeling the audio track~\cite{chai2024auroracap,wu2025e2dvc,tang2026takusen}.
Consequently, speech, non-speech sounds, and their interactions with visual events remain underrepresented, although these cues are essential for holistic and contextually grounded video understanding~\cite{wu2025ugc,tang2025videosalmonn2}.

Omni-modal video captioning moves beyond this vision-only formulation. Rather than simply appending an independent audio description to a visual caption, a high-quality omni-modal caption should faithfully preserve fine-grained and interdependent audiovisual evidence, including localized visual events, spoken content, non-speech sounds, and their temporal and semantic interactions~\cite{wu2025ugc,tang2025videosalmonn2,yao2026timechatcaptioner}.
However, explicitly optimizing models to faithfully preserve fine-grained audiovisual evidence throughout long, dense captions remains insufficiently explored.

A prevalent training paradigm relies on supervised fine-tuning (SFT) with high-quality audiovisual references~\cite{li2026asid}. Despite its effectiveness in transferring detailed audiovisual supervision, SFT conditions each token on reference prefixes rather than model-generated histories, providing limited supervision on how to recover from the model’s own deviations. As a result, errors can compound over long, information-dense captions~\cite{arora2022exposure}. 
Moreover, reference imitation provides no direct objective for improving the factual accuracy or audiovisual evidence coverage of captions produced during inference, and may instead transfer surface patterns or stylistic conventions from the teacher~\cite{gudibande2023false}.

Reinforcement learning complements SFT by optimizing models on their own rollouts, but its effectiveness hinges on reward design for open-ended captioning. 

Common caption rewards either compare captions with references or rely on model-based judgments, making them sensitive to reference formulation or evaluator preferences~\cite{pasunuru2017reinforced,oliveira2021ciderr,ahn2024tuning,gao2026cure}.
Recent visual-captioning methods instead use caption-only question answering to obtain proxy-verifiable rewards~\cite{xing2025caprl,yang2026caprlpp,tang2026cccaption}.
However, their supervision is derived primarily from raw visual inputs, providing limited control over which audiovisual evidence is tested.

Inspired by these complementary reward paradigms, we formulate fine-grained omni-modal captioning as proxy-verifiable audiovisual evidence alignment and propose \textbf{Verifiable Caption Reward (VCR)}, which combines reference-grounded evidence coverage, rubric-style decomposition, and proxy-verifiable question answering.
We begin with curated, fine-grained audiovisual annotations organized under a fixed attribute-level schema, which serves as a rubric-like specification of the evidence that a caption should preserve. A strong LLM then converts the attribute-specific claims into challenging fixed-answer multiple-choice questions. During training, a frozen, media-blind LLM answers these questions using only the generated caption, and exact-match accuracy yields attribute-level answerability signals that are aggregated into the final VCR reward. By providing structured, fixed-answer feedback conditioned on the attribute schema, VCR directly optimizes whether specified audiovisual evidence remains recoverable to the proxy from generated captions.

Reliable reward design is necessary but not sufficient for open-ended captioning: sequence-level rewards supervise complete captions but provide no explicit guidance on how models should allocate attention to relevant audiovisual evidence during generation. This limitation is particularly pronounced in long-form omni-modal captioning, where sparse acoustic cues must compete with dense visual tokens and an expanding textual history; prior work has separately documented attention-sink behavior in long-context generation and late-stage modality collapse in audio reasoning~\cite{xiao2023streamingllm,xiao2026mapo}.

To address this, we further propose \textbf{Advantage-Guided Attention Calibration (AGC)}. 
For each generated token, AGC treats the final-layer causal attention distribution over preceding audiovisual and textual tokens as a proxy for evidence allocation. Using the same VCR-derived group-relative advantages, AGC aligns current attention with positive-advantage rollout patterns and separates it from negative-advantage patterns.

By coupling caption-level evidence preservation with token-wise attention calibration through a shared advantage signal, VCR and AGC jointly encourage audiovisual evidence preservation and calibrated attention allocation throughout generation.
Using this combined objective, we train \textsc{VINTAGE}, a 3B omni-modal captioner that outperforms larger open-source baselines in fine-grained audiovisual coverage, modality-aware caption quality, caption-based QA, and audio reasoning, while reducing missing-information error.
These consistent gains demonstrate the effectiveness of our training design.

Our contributions are summarized as follows:
\begin{itemize}
    \item We propose Verifiable Caption Reward (VCR), which combines curated fine-grained audiovisual captions with attribute-level MCQs for GRPO. VCR provides structured and proxy-verifiable feedback over fine-grained audiovisual evidence, effectively supervising the model to preserve answerable audiovisual details beyond holistic caption scores.

    \item We introduce Advantage-Guided Attention Calibration (AGC), which uses group-relative rollout advantages to calibrate final-layer attention distributions during generation. AGC pulls current attention toward patterns associated with positive-advantage rollouts and pushes it away from patterns associated with negative-advantage rollouts.

    \item Based on VCR and AGC, we train VINTAGE, a 3B omni-modal captioning model. Extensive experiments show that \textsc{VINTAGE} outperforms larger open-source baselines across fine-grained captioning, caption-based QA, and audio reasoning.
\end{itemize}

\begin{figure*}[t]
\centering
\includegraphics[draft=false,width=\textwidth]{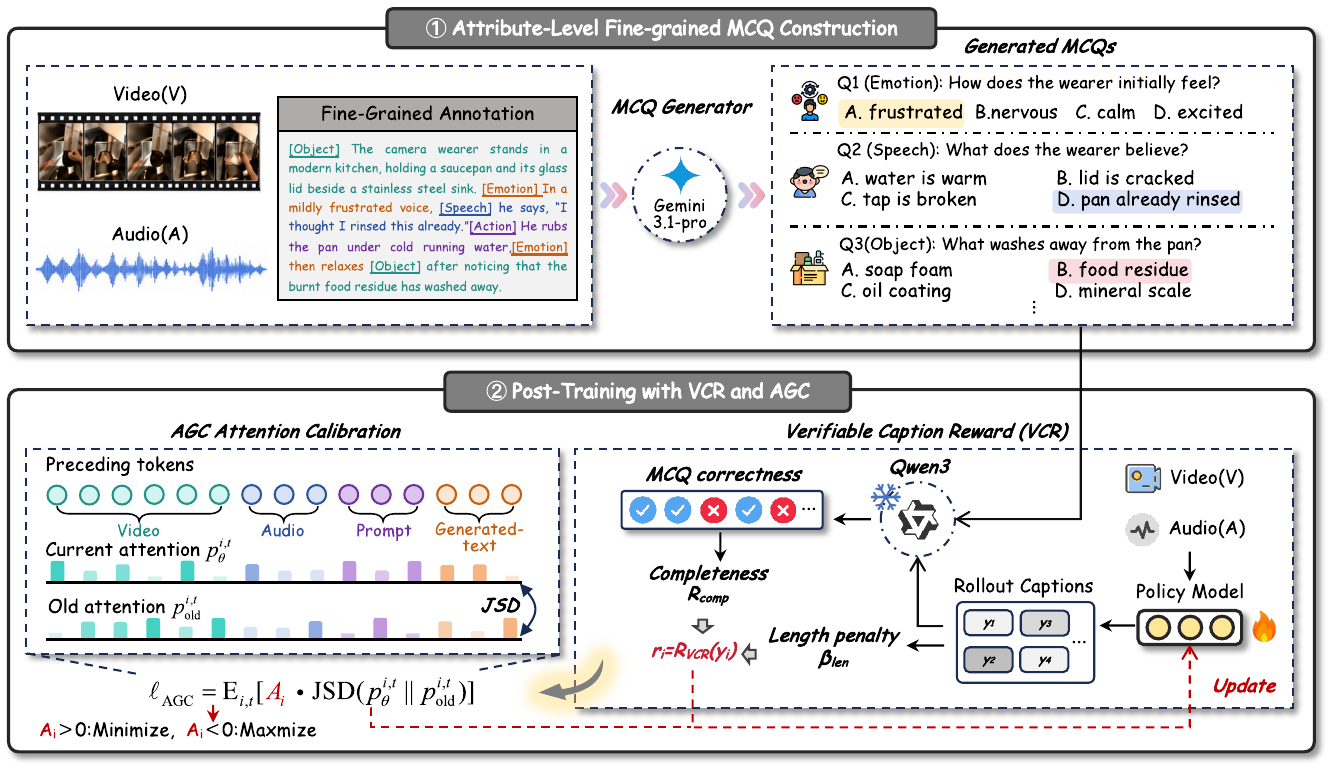}
\caption{
Overview of the post-training pipeline for VINTAGE.
(1) Curated fine-grained audiovisual annotations are converted into attribute-level MCQs with fixed answers. 
(2) During post-training, a frozen, media-blind proxy LLM answers the MCQs conditioned solely on each rollout caption, and the resulting accuracy, together with a length penalty, determines VCR.
The resulting group-relative advantages are used both to update the policy and to guide AGC, which calibrates final-layer attention. 
Together, VCR and AGC optimize what audiovisual evidence is preserved and how it is allocated throughout generation.
}
\label{fig:vintage_overview}
\end{figure*}

\section{Related Work}

\subsection{From Vision-Centric to Omni-Modal Video Captioning}

Substantial video-captioning research remains predominantly vision-centric: video MLLMs typically verbalize visible content without explicitly modeling the accompanying audio track or its interactions with visual events~\cite{lin2024videollava,bai2025qwen25vl,chen2024internvl25,chen2024videollmonline}. 
The emergence of omni-modal models has shifted video understanding toward joint audiovisual modeling~\cite{liu2023valor,videollama,cheng2024videollama2,sun2024videosalmonn,qwen25omni}. 
Representative omni-modal captioners include UGC-VideoCaptioner and video-SALMONN 2 for audiovisual integration~\cite{wu2025ugc,tang2025videosalmonn2}, AVoCaDO for temporal orchestration~\cite{chen2025avocado}, and Omni-Captioner and ASID-Captioner for fine-grained perception~\cite{ma2026omnicaptioner,li2026asid}. 
Many existing efforts emphasize data construction and supervised training, while recent RL methods optimize specific properties such as temporal coherence, acoustic completeness, or event binding~\cite{chen2025avocado,wang2026avscap}. 

Building on these advances, we further investigate more effective post-training for long, dense omni-modal captioning by verifiably rewarding fine-grained evidence preservation and calibrating attention allocation during generation.

\subsection{Reinforcement Learning for Captioning}

Applying reinforcement learning to open-ended captioning hinges on reward design.
Existing approaches broadly follow three paradigms: reference-grounded rewards compare rollouts with captions, events, or keypoints but remain tied to reference coverage and formulation~\cite{pasunuru2017reinforced,oliveira2021ciderr,tang2025videosalmonn2,chen2025avocado,wang2026avscap}; 
model-based rewards use holistic judgments, structured rubrics, or claim-level verification, but rely on evaluator-assigned scores that are difficult to verify and may inherit LLM biases~\cite{ahn2024tuning,xu2025videocapr1,huang2026rubicap,gao2026cure}; 
and proxy-verifiable rewards test whether source content can be recovered from generated captions~\cite{xing2025caprl,yang2026caprlpp,tang2026cccaption}.
These proxy-verifiable methods remain primarily visual, and QA pairs synthesized from raw inputs can inherit VLM perceptual biases and offer limited control over evidence coverage.

VCR instead uses curated, attribute-structured audiovisual annotations to define the evidence scope and compiles them into fixed-answer MCQs. It thereby combines reference-grounded coverage, rubric-like decomposition, and proxy-verifiable answerability to optimize attribute-conditioned evidence preservation, with the resulting advantages further supporting AGC.

\subsection{Attention and Evidence Allocation}

Long autoregressive generation is vulnerable to attention misallocation: semantically uninformative positions can attract disproportionate attention, visual reliance can decay with response length, and audio reasoning may drift toward language priors during reinforcement learning~\cite{xiao2023streamingllm,jian2025reflectionv,xiao2026mapo}. 
Recent multimodal post-training methods therefore introduce attention-aware objectives to sustain visual grounding or reinforce task-relevant regions~\cite{ou2026sayo,qian2026vstar}; 
however, open-ended audiovisual captions provide no token-level targets specifying where each response token should attend. In parallel, on-policy learning reuses model-generated rollouts to provide denser supervision, ranging from token-level self-distillation and comparison of successful and failed trajectories to hidden-state and internal information-routing alignment~\cite{zhao2026opsd,yang2026rlsd,lin2026visd,yu2026mopd,yang2026oprd,li2026ral}. 

Motivated by these directions, our AGC couples VCR with attention calibration for long, dense omni-modal captioning. Using shared group-relative advantages, it treats the rollout policy's final-layer attention distributions over audio, visual, prompt, and previously generated text tokens as signed anchors, reinforcing cross-modal allocation patterns associated with better evidence preservation without explicit attention labels.

\section{Method}

Given a video \(V\), its audio track \(A\), and a captioning prompt \(x\), the policy model \(\pi_\theta\) generates a caption \(y=(y_1,\ldots,y_T)\).
VINTAGE optimizes this generation process with two coupled signals, as illustrated in Figure~\ref{fig:vintage_overview}.
First, a verifiable fine-grained caption reward converts annotation-derived multiple-choice questions into a scalar answerability score for each generated caption.
Second, Advantage-Guided Attention Calibration (AGC) uses the same group-relative advantages to regularize final-layer attention distributions during actor updates.
The following sections define the reward construction, the reward-based policy objective, the attention calibration objective, and the combined training loss.

\begin{figure*}[t]
\centering
\includegraphics[draft=false,width=\textwidth]{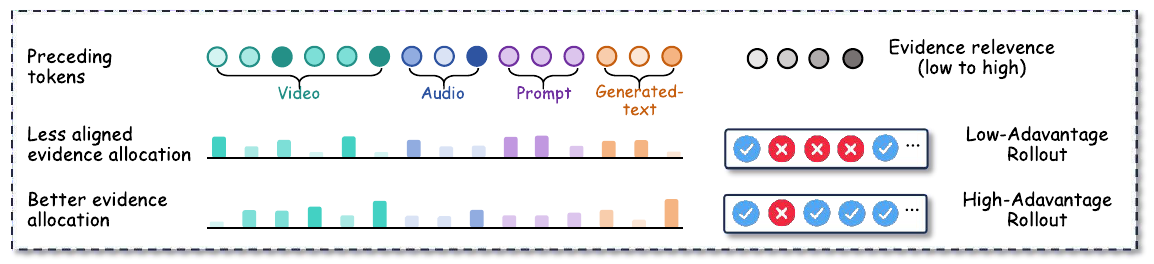}
\caption{Advantage-Guided Attention Calibration in VINTAGE.
For each generated token, AGC treats the final-layer causal attention distribution over preceding video, audio, and text tokens as an evidence-allocation policy.
Above-group-average rollouts pull current attention toward their rollout-policy patterns, whereas below-group-average rollouts push it away.}
\label{fig:agc_attention}
\end{figure*}

\subsection{Verifiable Fine-Grained Caption Reward}

\noindent\textbf{MCQ supervision construction.}
For each training instance, we use a video \(V\), its audio track \(A\), a caption prompt \(x\), and a curated fine-grained audiovisual annotation \(c^\star\).
The all-attribute annotation serves as an explicit evidence rubric: it specifies the fine-grained facts that should remain recoverable from a generated caption and determines the correct answers, while \((V,A)\) provides instance-specific context for constructing plausible distractors.
Conditioned jointly on these inputs, an MCQ generator produces
\(\mathcal{Q}=\{(q_k,a_k)\}_{k=1}^{K}\), where \(q_k\) and \(a_k\) denote a multiple-choice question and its correct option.
The questions are each assigned to one of eight predefined attributes, jointly providing attribute-level supervision over complementary visual, auditory, temporal, and semantic evidence and encouraging the caption to preserve recoverable information across all dimensions rather than optimizing an undifferentiated holistic score.
Unlike generic media-derived QA, this annotation-anchored and attribute-conditioned construction adapts caption-based verifiability to fine-grained omni-modal supervision.
See Appendix~\ref{app:mcq} for the prompt.

\begin{table*}[t]
\centering
{\small
\setlength{\tabcolsep}{3.6pt}
\begin{tabular}{cccccccc}
\toprule
\multirow{2}{*}{\textbf{Model}} & \multirow{2}{*}{\textbf{Size}} & \textbf{Camera} & \textbf{Short} & \textbf{Background} & \textbf{Main Object} & \textbf{Detail} & \textbf{Avg.} \\
\cmidrule(lr){3-8}
 & & Score / Acc $\uparrow$ & Score / Acc $\uparrow$ & Score / Acc $\uparrow$ & Score / Acc $\uparrow$ & Score / Acc $\uparrow$ & Score / Acc $\uparrow$ \\
\midrule
\closed{Gemini-3.0-Pro}$^\dagger$ & \closed{--} & \closed{2.63 / 50.3} & \closed{1.71 / 32.4} & \closed{2.81 / 54.6} & \closed{2.80 / 54.5} & \closed{2.71 / 51.9} & \closed{2.53 / 48.7} \\
Qwen2.5-Omni & 3B & 2.10 / 39.7 & 1.39 / 25.7 & 2.16 / 41.7 & 2.12 / 40.6 & 2.08 / 39.3 & 1.97 / 37.4 \\
Qwen2.5-Omni & 7B & 2.12 / 40.6 & 1.42 / 26.5 & 2.17 / 41.8 & 2.15 / 41.2 & 2.08 / 39.6 & 1.98 / 37.9 \\
Qwen3-Omni-Instruct & 30B-A3B & 2.18 / 41.9 & 1.46 / 24.7 & 2.33 / 45.7 & 2.32 / 45.2 & 2.21 / 42.7 & 2.10 / 40.1 \\
Qwen3-Omni-Captioner & 30B-A3B & 2.15 / 41.3 & 1.45 / 27.2 & 2.29 / 44.9 & 2.29 / 44.8 & 2.18 / 41.9 & 2.07 / 40.0 \\
ASID-Captioner & 3B & 2.77 / 53.3 & 1.78 / 33.0 & 2.91 / 56.9 & 2.91 / 56.6 & 2.82 / 54.4 & 2.63 / 50.9 \\
ASID-Captioner & 7B & 2.82 / 54.8 & 1.81 / 33.8 & \underline{2.99 / 58.8} & \underline{2.97 / 58.3} & \underline{2.88 / 55.9} & \underline{2.69 / 52.3} \\
AVoCaDO & 7B & \underline{2.84 / 54.9} & \textbf{1.83 / 34.4} & 2.93 / 57.6 & 2.88 / 56.1 & 2.82 / 54.6 & 2.66 / 51.5 \\
\textbf{VINTAGE (Ours)} & 3B & \textbf{2.89 / 56.4} & \underline{1.82 / 34.0} & \textbf{3.04 / 59.8} & \textbf{3.02 / 59.4} & \textbf{2.94 / 57.2} & \textbf{2.74 / 53.4} \\
\bottomrule
\end{tabular}
}
\caption{Attribute-wise VDC captioning performance. Each cell reports GPT-5.4 score / accuracy (higher is better). Bold and underlined values denote the best and second-best open-source results; \(^{\dagger}\) marks closed-source models.}
\label{tab:vdc}
\end{table*}

\noindent\textbf{Verifiable reward optimization.}
Given a generated caption \(y\), a frozen language-model proxy \(\phi\) answers each question using only \(y\) as textual evidence.
We define the MCQ answerability score as

\begin{equation}
R_{\mathrm{comp}}(y)
=
\frac{1}{K}
\sum_{k=1}^{K}
\mathbf{1}\left[\phi(y,q_k)=a_k\right].
\label{eq:comp_reward}
\end{equation}

This score measures the proportion of fine-grained questions answered correctly by the proxy using the generated caption.
Because indiscriminately adding details may raise MCQ answerability while increasing unsupported content, we introduce a soft length penalty between \(L_{\mathrm{start}}\) and \(L_{\max}\) to discourage such reward hacking:

\begin{equation}
p_{\mathrm{len}}(y)
=
\operatorname{clip}\left(
\frac{|y|-L_{\mathrm{start}}}
{L_{\max}-L_{\mathrm{start}}},
0,
1
\right).
\label{eq:length_penalty}
\end{equation}

Combining answerability and length control, the verifiable caption reward is

\begin{equation}
R_{\mathrm{VCR}}(y)
=
\alpha R_{\mathrm{comp}}(y)
-
\beta p_{\mathrm{len}}(y),
\label{eq:reward}
\end{equation}

where \(\alpha>0\) scales answerability and \(\beta\geq0\) weights verbosity control.

For each input, the fixed rollout policy \(\pi_{\theta_{\mathrm{old}}}\) samples \(G\) captions \(\{y_i\}_{i=1}^{G}\) with rewards \(r_i=R_{\mathrm{VCR}}(y_i)\).
Their mean-centered group-relative advantages are

\begin{equation}
A_i
=
r_i
-
\frac{1}{G}
\sum_{j=1}^{G}r_j.
\label{eq:advantage}
\end{equation}

We use GRPO~\cite{shao2024deepseekmath} with group-wise mean centering but no variance normalization, following Dr.\ GRPO~\cite{liu2025understanding}, to avoid group-dependent rescaling of VCR advantages.
Following DAPO~\cite{yu2025dapo}, we omit reference-policy KL regularization, use asymmetric clipping to preserve exploration, and average the loss over valid response tokens to avoid underweighting longer captions; dual-clip PPO~\cite{ye2020mastering} further bounds negative-advantage updates.
For response token \(t\), let \(z_{i,t}=(x,V,A,y_{i,<t})\),
\(\rho_{i,t}=\pi_\theta(y_{i,t}\mid z_{i,t})/
\pi_{\theta_{\mathrm{old}}}(y_{i,t}\mid z_{i,t})\), and
\(\bar{\rho}_{i,t}=\operatorname{clip}(\rho_{i,t},1-\epsilon_l,1+\epsilon_h)\).
Using these VCR-derived advantages, we optimize the policy with the following PPO-style dual-clipped GRPO objective:

\begin{equation}
\begin{gathered}
\mathcal{L}_{\mathrm{GRPO}}^{\mathrm{VCR}}
=-\mathbb{E}_{i,t}\!\left[S(\rho_{i,t},A_i)\right],\\[4pt]
S(\rho,A)
=\begin{cases}
\min(\rho A,\bar{\rho}A), & A\geq0,\\[1.5pt]
\max\!\left(\min(\rho A,\bar{\rho}A),cA\right), & A<0,
\end{cases}
\end{gathered}
\label{eq:grpo}
\end{equation}

where \(0<\epsilon_l<1\) and \(\epsilon_h>0\) specify asymmetric ratio clipping, \(c>1\) is the dual-clip bound, and the expectation averages over valid response tokens.

\subsection{Advantage-Guided Attention Calibration}

The scalar reward in Eq.~\ref{eq:reward} provides rollout-level supervision.
For long-form omni-modal generation, the actor must also allocate token-level attention across video, audio, prompt, and previously generated text.
AGC introduces an auxiliary objective that calibrates this evidence allocation.
Figure~\ref{fig:agc_attention} illustrates the calibration signal.

For each generated token position \(t\) in caption \(y_i\), we extract the final-layer causal attention distribution, averaged across heads:

\begin{equation}
p_\theta^{i,t}(s)=
\frac{\omega_\theta^{i,t,s}}{\sum_{u\in\mathcal{P}_{i,t}}\omega_\theta^{i,t,u}},
\quad s\in\mathcal{P}_{i,t}.
\label{eq:attention_policy}
\end{equation}

Here \(\omega_\theta^{i,t,s}\) denotes the head-averaged final-layer causal attention weight assigned to prefix position \(s\) when predicting \(y_{i,t}\), and \(\mathcal{P}_{i,t}\) indexes the non-padding tokens in \(z_{i,t}=(x,V,A,y_{i,<t})\).
Let \(\tilde p_{\mathrm{old}}^{i,t}=\operatorname{sg}(p_{\mathrm{old}}^{i,t})\) denote the corresponding stop-gradient distribution from the rollout policy.
We measure their Jensen--Shannon divergence as

\begin{equation}
\begin{aligned}
D_{i,t}^{\mathrm{JS}}
&=\tfrac{1}{2}\mathrm{KL}(p_\theta^{i,t}\Vert m^{i,t})
+\tfrac{1}{2}\mathrm{KL}(\tilde p_{\mathrm{old}}^{i,t}\Vert m^{i,t}),\\
m^{i,t}&=\tfrac{1}{2}(p_\theta^{i,t}+\tilde p_{\mathrm{old}}^{i,t}).
\end{aligned}
\label{eq:attention_jsd}
\end{equation}

Using the VCR-derived advantage \(A_i\) from Eq.~\ref{eq:advantage}, we average over rollouts and valid response positions to define

\begin{equation}
\mathcal{L}_{\mathrm{AGC}}
=
\mathbb{E}_{i,t}\!\left[A_iD_{i,t}^{\mathrm{JS}}\right],
\label{eq:agc}
\end{equation}

Positive advantages align current attention with above-group-average rollout patterns, whereas negative advantages increase divergence from below-group-average patterns.
Because \(\tilde p_{\mathrm{old}}^{i,t}\) is stop-gradient, VCR determines which evidence-allocation patterns AGC reinforces or discourages.

\noindent\textbf{Objective aggregation.}
The reported KL-free actor objective, with \(\lambda_{\mathrm{AGC}}\geq0\), is

\begin{equation}
\mathcal{L}_{\mathrm{actor}}
=
\mathcal{L}_{\mathrm{GRPO}}^{\mathrm{VCR}}
+\lambda_{\mathrm{AGC}}\mathcal{L}_{\mathrm{AGC}}.
\label{eq:total_objective}
\end{equation}

\section{Experiments}

\subsection{Training Data}

Training consists of an SFT cold start followed by RL.
To avoid evaluation leakage, all training videos are sourced from LLaVA-Video-178K~\cite{zhang2024videoinstruction} and FineVideo~\cite{farre2024finevideo}, whose clips span durations of up to three minutes.
For these videos, we select the corresponding fine-grained annotations from ASID-1M~\cite{li2026asid}, which provide reliable supervision across eight attributes: camera, scene, character, emotion, narrative element, action, speech, and object.
We further filter and refine these annotations with Gemini-3.1-Pro to produce high-quality supervision for subsequent MCQ construction.
The SFT stage uses 158K all-attribute captioning examples, comprising short YouTube clips of up to 30 seconds from LLaVA-Video-178K and a selected subset of FineVideo.
For RL, we select 36K medium-to-long clips from the 30--60s and one-to-two-minute splits of LLaVA-Video-178K.
Using the comprehensive, quality-refined attribute-level caption for each clip, we prompt Gemini-3.1-Pro to generate ten MCQs spanning all eight attributes, yielding 360K QA pairs in total.
We further filter out and replace MCQs that the proxy answers correctly without a caption.
Otherwise, language priors could inflate VCR scores even when the generated caption omits the relevant evidence.

\subsection{Experimental Setup}
\label{sec:experimental_setup}

Starting from the Qwen2.5-Omni-3B~\cite{qwen25omni} SFT checkpoint, we run 320 GRPO steps with a global batch of 28 prompts and 4 rollouts per prompt.
Across experiments, we use 16 H800 GPUs. Each run uses 8 GPUs (7 for policy training and 1 for the frozen reward proxy).
We disable KL regularization and set the maximum response length to \(L_{\max}=2600\) tokens.
For VCR, we set K=10 for MCQs and use a frozen Qwen3-8B as a text-only reward proxy that answers the attribute-level MCQs using only the policy-generated caption, with its exact-match accuracy defining \(R_{\mathrm{comp}}\).
We set the reward scale \(\alpha=2\); for the length penalty, \(L_{\mathrm{start}}=2088\) and \(\beta=0.3\).
For AGC, we set \(\lambda_{\mathrm{AGC}}=5\) and use a minibatch size of 7.
Each training step takes 780.3~s on average, including 12.1~s for proxy scoring. Compared with VCR alone, AGC adds 196~s per step and 9.6~GiB of peak memory per policy GPU.
See Appendices~\ref{app:training} and~\ref{app:evaluation} for training and evaluation details.

\subsection{Main Results}

\begin{table*}[t]
\centering

\begin{minipage}[t]{0.49\textwidth}
\centering
\small
\setlength{\tabcolsep}{2.5pt}
\textbf{(a) UGC-VideoCap quality.}

\begin{tabular*}{\linewidth}{@{\extracolsep{\fill}}lccccc@{}}
\toprule
\textbf{Model} & \textbf{Size}
& \textbf{Visual} $\uparrow$
& \textbf{Audio} $\uparrow$
& \textbf{Detail} $\uparrow$
& \textbf{Avg.} $\uparrow$ \\
\midrule
\closed{Gemini-3.0-Pro}$^\dagger$ & \closed{--}
& \closed{77.94} & \closed{67.51}
& \closed{76.44} & \closed{73.96} \\
Qwen2.5-Omni & 3B & 69.93 & 36.98 & 61.88 & 56.26 \\
Qwen2.5-Omni & 7B & 69.23 & 38.14 & 62.28 & 56.55 \\
Qwen3-Omni-Inst. & 30B-A3B
& \underline{75.52} & 55.84 & 71.85 & 67.73 \\
Qwen3-Omni-Capt. & 30B-A3B
& 74.61 & 58.88 & 71.15 & 68.21 \\
ASID-Captioner & 3B & 74.89 & 60.54 & 71.91 & 69.12 \\
ASID-Captioner & 7B
& 75.14 & 61.98 & \underline{73.39} & \underline{70.17} \\
AVoCaDO & 7B
& 74.89 & \underline{64.00} & 70.59 & 69.83 \\
\textbf{VINTAGE (Ours)} & 3B
& \textbf{77.30} & \textbf{64.40}
& \textbf{75.46} & \textbf{72.39} \\
\bottomrule
\end{tabular*}
\end{minipage}
\hfill
\begin{minipage}[t]{0.49\textwidth}
\centering
\small
\setlength{\tabcolsep}{2.5pt}
\textbf{(b) Video-SALMONN2 reliability.}

\begin{tabular*}{\linewidth}{@{\extracolsep{\fill}}lcccc@{}}
\toprule
\textbf{Model} & \textbf{Size}
& \textbf{Miss} $\downarrow$
& \textbf{Hall.} $\downarrow$
& \textbf{Total} $\downarrow$ \\
\midrule
\closed{Gemini-3.0-Pro}$^\dagger$ & \closed{--}
& \closed{17.87} & \closed{13.42} & \closed{31.29} \\
Qwen2.5-Omni & 3B & 49.09 & \underline{8.79} & 57.88 \\
Qwen2.5-Omni & 7B & 46.12 & 10.56 & 56.68 \\
Qwen3-Omni-Inst. & 30B-A3B
& 38.50 & \textbf{8.22} & 46.72 \\
Qwen3-Omni-Capt. & 30B-A3B
& 31.53 & 11.12 & 42.65 \\
ASID-Captioner & 3B & 23.29 & 13.66 & 36.95 \\
ASID-Captioner & 7B
& 21.80 & 12.81 & \underline{34.61} \\
AVoCaDO & 7B
& \underline{21.70} & 21.78 & 43.48 \\
\textbf{VINTAGE (Ours)} & 3B
& \textbf{16.66} & 16.30 & \textbf{32.96} \\
\bottomrule
\end{tabular*}
\end{minipage}

\caption{
Complementary audiovisual captioning results.
Left: UGC-VideoCap modality-aware caption quality, where higher is better.
Right: Video-SALMONN2 reliability; lower is better for missing, hallucination,
and total error.
}
\label{tab:cap_results}
\end{table*}

\noindent\textbf{Evaluation configuration.}
VDC~\cite{chai2024auroracap} explicitly scores fine-grained evidence preservation across camera, short summary, background, main object, and detail; UGC-VideoCap~\cite{wu2025ugc} separately evaluates visual, audio, and detail quality; and Video-SALMONN2~\cite{tang2025videosalmonn2} diagnoses missing and hallucinated audiovisual content.
WorldSense~\cite{hong2025worldsense} and Daily-Omni~\cite{zhou2025dailyomni} use the generated caption as the sole QA context, testing whether preserved evidence supports unseen questions, while MMAU~\cite{sakshi2024mmau} and MMAR~\cite{ma2025mmar} test transfer beyond captioning to direct audio reasoning.
We use GPT-5.4 for model-based scoring and caption-only QA, and official answer matching for MMAU and MMAR.
Among specialized captioners, ASID-Captioner~\cite{li2026asid} is optimized for fine-grained audiovisual captioning; AVoCaDO~\cite{chen2025avocado} offers a complementary RL baseline whose GRPO rewards target temporal coherence and dialogue accuracy.

\noindent\textbf{Fine-grained evidence coverage.}
Table~\ref{tab:vdc} reports attribute-level results on VDC.
VINTAGE attains the highest average score and accuracy among the evaluated models, reaching \(2.74/53.4\).
Compared with its Qwen2.5-Omni-3B base model, it gains 0.77 in score and 16.0 accuracy points, with improvements across all five caption attributes.
These consistent gains demonstrate the effectiveness of our fine-grained captioning post-training; notably, the 3B VINTAGE surpasses ASID-Captioner-7B, which shares the same fine-grained captioning objective, and even outperforms the closed-source Gemini-3.0-Pro by 4.7 points.

\noindent\textbf{Balanced audiovisual integration and reliability.}
UGC-VideoCap (Table~\ref{tab:cap_results}a) targets unconstrained short-form videos with intertwined visual and auditory cues.
VINTAGE ranks first among open-source models in visual, audio, detail, and average quality, outperforming ASID-Captioner-7B by 2.22 points.
These gains indicate that our post-training strengthens auditory evidence while preserving visual detail and multimodal coherence.
On Video-SALMONN2 (Table~\ref{tab:cap_results}b), VINTAGE achieves a missing-information error of 16.66, even lower than Gemini-3.0-Pro at 17.87.
Although Gemini retains a lower hallucination error (13.42 vs.\ 16.30), VINTAGE achieves the lowest total error among open-source models at 32.96, reflecting a favorable coverage--hallucination trade-off.
This balance is consistent with VCR's emphasis on preserving recoverable audiovisual evidence.

\noindent\textbf{Evidence preservation for downstream reasoning.}
WorldSense spans carefully curated questions on real-world spatial, temporal, and acoustic understanding, while Daily-Omni emphasizes cross-modal event alignment, sequencing, and reasoning.
Using generated captions as the sole QA context, VINTAGE achieves the best open-source accuracy on both benchmarks (Table~\ref{tab:wsdo}), surpassing the respective runners-up on WorldSense (32.53 vs.\ 31.31) and Daily-Omni (59.31 vs.\ 57.64).
Together, these results show that VINTAGE produces captions that exhibit spatial awareness and cross-modal temporal alignment while retaining fine-grained acoustic evidence, thereby supporting downstream reasoning across diverse real-world audiovisual scenarios.

\begin{table}[t]
\centering
{\small
\setlength{\tabcolsep}{1mm}
\begin{tabular*}{\columnwidth}{@{\extracolsep{\fill}}lccc@{}}
\toprule
\textbf{Model} & \textbf{Size} & \textbf{World-Sense} $\uparrow$ & \textbf{Daily-Omni} $\uparrow$ \\
\midrule
\closed{Gemini-3.0-Pro}$^\dagger$ & \closed{--} & \closed{41.96} & \closed{71.60} \\
Qwen2.5-Omni & 3B & 9.90 & 18.46 \\
Qwen2.5-Omni & 7B & 11.89 & 18.80 \\
Qwen3-Omni-Inst. & 30B-A3B & 16.93 & 33.67 \\
Qwen3-Omni-Capt. & 30B-A3B & 21.40 & 42.02 \\
ASID-Captioner & 3B & 28.50 & 54.72 \\
ASID-Captioner & 7B & 30.33 & \underline{57.64} \\
AVoCaDO & 7B & \underline{31.31} & 50.04 \\
\textbf{VINTAGE (Ours)} & 3B & \textbf{32.53} & \textbf{59.31} \\
\bottomrule
\end{tabular*}
}
\caption{Caption-only QA accuracy on WorldSense and Daily-Omni using GPT-5.4; higher is better.}
\label{tab:wsdo}
\end{table}

\begin{table}[t]
\centering
{\small
\setlength{\tabcolsep}{1mm}
\begin{tabular*}{\columnwidth}{@{\extracolsep{\fill}}lccc@{}}
\toprule
\textbf{Model} & \textbf{Size}
& \textbf{MMAU} $\uparrow$
& \textbf{MMAR} $\uparrow$ \\
\midrule
\closed{Gemini-3.0-Pro}$^\dagger$ & \closed{--} & \closed{62.4} & \closed{63.9} \\
Qwen2.5-Omni & 3B & 60.9 & 56.6 \\
Qwen2.5-Omni & 7B & 61.4 & 56.4 \\
ASID-Captioner & 3B & \underline{63.1} & 62.0 \\
ASID-Captioner & 7B & 60.4 & 54.4 \\
Qwen3-Omni-Inst. & 30B-A3B & 61.8 & 60.9 \\
Qwen3-Omni-Capt. & 30B-A3B & 63.0 & \underline{62.7} \\
\textbf{VINTAGE (Ours)} & 3B & \textbf{63.5} & \textbf{63.9} \\
\bottomrule
\end{tabular*}
}
\caption{Audio reasoning accuracy on MMAU and MMAR using official answer matching; higher is better.}
\label{tab:mmau}
\end{table}

\begin{figure*}[t]
\centering
\includegraphics[width=\textwidth]{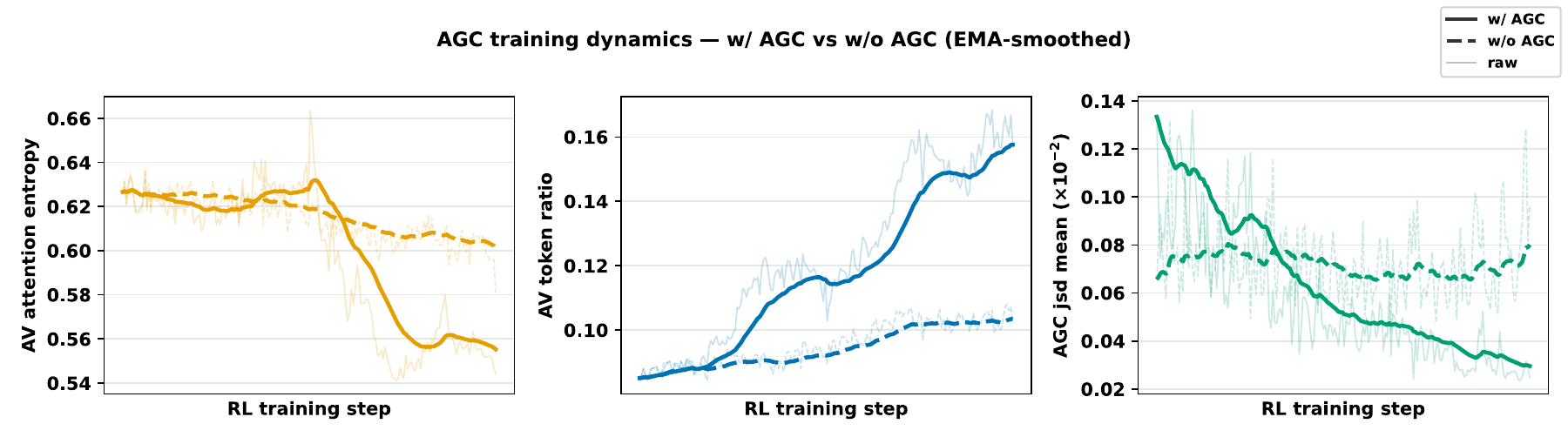}
\caption{Training dynamics for joint VCR+AGC (solid) and VCR-only (dashed); light and bold curves show raw and EMA-smoothed values, respectively. During caption generation, audiovisual (AV) token ratio measures the fraction of attention mass assigned to AV input tokens, AV attention entropy measures the normalized conditional entropy over those tokens, and AGC JSD measures the mean current-to-rollout attention divergence.}
\label{fig:agc_curves}
\end{figure*}

\noindent\textbf{Generalization to audio-only reasoning.}
Table~\ref{tab:mmau} evaluates whether audiovisual post-training transfers to audio-only reasoning over speech, environmental sounds, music, and their mixtures.
VINTAGE achieves the best open-source results on both MMAU and MMAR.
Despite its 3B scale, it outperforms Qwen3-Omni-Captioner-30B-A3B by 0.5 points on MMAU and 1.2 points on MMAR.
Together with its UGC-VideoCap audio gain, this transfer suggests that VINTAGE's evidence-oriented post-training is not tied to visual context and remains effective when the available media evidence is purely acoustic.

\begin{table}[t]
\centering
{\small
\setlength{\tabcolsep}{1mm}
\begin{tabular*}{\columnwidth}{@{\extracolsep{\fill}}lccc@{}}
\toprule
\textbf{Training Recipe}
& \shortstack{\textbf{VDC}\\\textbf{Avg.} $\uparrow$}
& \shortstack{\textbf{V-SAL.}\\\textbf{Total} $\downarrow$}
& \shortstack{\textbf{Daily-}\\\textbf{Omni} $\uparrow$} \\
\midrule
Qwen2.5-Omni-3B            & 1.97 / 37.4 & 57.88 & 18.46 \\
SFT cold start             & 2.65 / 51.3 & 39.46 & 51.63 \\
SFT \(\rightarrow\) RL (VCR) & \underline{2.69 / 52.3} & \underline{35.67} & \underline{57.48} \\
\textbf{SFT \(\rightarrow\) RL (VCR+AGC)} & \textbf{2.74 / 53.4} & \textbf{32.96} & \textbf{59.31} \\
\bottomrule
\end{tabular*}
}
\caption{Stage-wise ablation from Qwen2.5-Omni-3B. Both RL variants start from the same SFT cold-start checkpoint; the final recipe is VINTAGE.}
\label{tab:ablation_agc}
\end{table}

\subsection{Ablation Study}
\label{sec:ablation_agc}

Table~\ref{tab:ablation_agc} compares the SFT checkpoint, VCR-only RL, and joint VCR+AGC across three complementary benchmarks: VDC, Video-SALMONN2, and Daily-Omni, which assess fine-grained coverage, caption reliability, and caption-based reasoning, respectively. 
Starting from the SFT checkpoint, VCR improves VDC from \(2.65/51.3\) to \(2.69/52.3\), reduces Video-SALMONN2 total error from 39.46 to 35.67, and raises Daily-Omni from 51.63 to 57.48. 
Compared with VCR alone, joint VCR+AGC further improves VDC to \(2.74/53.4\), lowers total error to 32.96, and raises Daily-Omni to 59.31, supporting the complementary contribution of AGC.

The training curves in Figure~\ref{fig:agc_curves} further reveal how AGC complements VCR by tracing the evolution of caption-token attention to audiovisual inputs during RL training.
With AGC, AV token ratio rises steadily, indicating growing use of source evidence, while AV attention entropy falls, showing more selective focus on details needed for fine-grained audiovisual captioning.
AGC JSD is the divergence term used by the calibration loss between current- and rollout-policy attention.
It steadily decreases with AGC, showing progressive convergence during training, but only fluctuates mildly without AGC.
Overall, AGC increases and concentrates audiovisual attention while reducing current-to-rollout attention divergence.

\section{Limitations}

While VCR and AGC provide complementary gains, their current implementations remain constrained by the cost of proxy inference and the scope of attention guidance. 
VCR relies on a separate frozen proxy to answer ten MCQs per rollout caption. Although its fixed-answer scoring is transparent, the additional inference increases RL latency and computational overhead; 
lightweight or distilled proxies and asynchronous scoring could improve scalability. 
For AGC, despite the stable attention dynamics and consistent gains enabled by rollout-derived self-guidance, its supervision remains restricted to the policy's own trajectories.
Future work could incorporate stronger teacher-derived targets, adaptive weighting across functionally specialized heads and layers, and attribute-conditioned objectives that emphasize audio or visual evidence according to the target attribute.

\section{Conclusion}

To enable effective reinforcement learning for open-ended omni-modal captioning, we introduce VCR, which converts attribute-level annotations into proxy-verifiable MCQ rewards, and AGC, which uses rollout advantages to calibrate attention patterns associated with audiovisual evidence preservation. 
Using these complementary objectives, we post-train VINTAGE, a 3B omni-modal video captioner designed to preserve fine-grained audiovisual evidence. 
Across benchmarks spanning fine-grained captioning, caption-based QA, and audio-only reasoning, VINTAGE consistently improves over its base model and competes strongly with larger open-source models, demonstrating both the downstream utility of its captions and generalization to audio-only understanding. 
More broadly, these findings suggest that combining proxy-verifiable caption rewards with attention-level calibration offers a structured alternative to holistic caption scoring for open-ended omni-modal post-training.

{\small
\FloatBarrier

}

\onecolumn
\raggedbottom
\pagestyle{plain}
\appendix
\setcounter{figure}{0}
\setcounter{table}{0}
\setcounter{equation}{0}
\setcounter{algorithm}{0}
\renewcommand{\thefigure}{A\arabic{figure}}
\renewcommand{\thetable}{A\arabic{table}}
\renewcommand{\theequation}{A\arabic{equation}}
\renewcommand{\thealgorithm}{A\arabic{algorithm}}
\begin{center}
{\fontsize{17.28}{20.74}\selectfont Supplementary Material for VINTAGE: Reinforcing Omni-Modal
Captioning with Verifiable Fine-Grained Caption Reward and
Advantage-Guided Attention Calibration\par}
\vspace{1.2em}
{\fontsize{12}{14.4}\selectfont Yuk Kwan CHONG, Weihao Gao, Qiao Jin,\\
Zeyu Xie, Haorong Hong, Yuexian Zou\par}
\end{center}
\vspace{0.8em}
\begin{center}\textbf{Abstract}\end{center}
\begin{quotation}
\small
This supplement documents the data, optimization, and evaluation
pipeline behind VINTAGE.  It first presents three complete qualitative
examples with an attribute-level analysis of cross-lingual speech
grounding, procedural audiovisual binding, and long-horizon dialogue
preservation.  It then specifies the end-to-end VCR--AGC algorithm,
including rollout and minibatch semantics, together with the full SFT
and RL configurations.  For reproducibility, we provide the
eight-attribute MCQ schema, generation prompt, multi-stage quality
filtering procedure, a complete construction example, and the frozen
proxy's prompt and exact-match scoring rules.  We further expand AGC
with implementation details for attention extraction and masking, the
signed calibration objective, its gradient interpretation, and memory
complexity.  We conclude with the evaluation protocols and an analysis of
caption length, missing information, and hallucinations on Video-SALMONN2.
\end{quotation}

\begin{flushleft}{\fontsize{14.4}{17.28}\selectfont\bfseries Supplementary Contents}\end{flushleft}
\begingroup
\small
\makeatletter
\@dottedtocline{1}{0pt}{1.8em}{\bfseries\ref{app:cases}\quad Qualitative Case Studies and Attribute-Level Analysis}{\pageref{app:cases}}
\@dottedtocline{2}{1.8em}{2.5em}{\ref{app:case_analysis}\quad Attribute-Level Evidence Recoverability}{\pageref{app:case_analysis}}
\@dottedtocline{1}{0pt}{1.8em}{\bfseries\ref{app:algorithm}\quad End-to-End VCR--AGC Training Algorithm}{\pageref{app:algorithm}}
\@dottedtocline{1}{0pt}{1.8em}{\bfseries\ref{app:training}\quad SFT and RL Training Configuration}{\pageref{app:training}}
\@dottedtocline{2}{1.8em}{2.5em}{\ref{supp:contents:5}\quad Supervised Fine-Tuning}{\pageref{supp:contents:5}}
\@dottedtocline{2}{1.8em}{2.5em}{\ref{supp:contents:6}\quad Reinforcement Learning}{\pageref{supp:contents:6}}
\@dottedtocline{2}{1.8em}{2.5em}{\ref{app:training_efficiency}\quad Training Efficiency}{\pageref{app:training_efficiency}}
\@dottedtocline{1}{0pt}{1.8em}{\bfseries\ref{app:mcq}\quad Attribute-Level MCQ Construction}{\pageref{app:mcq}}
\@dottedtocline{2}{1.8em}{2.5em}{\ref{supp:contents:9}\quad Attribute Schema and Input}{\pageref{supp:contents:9}}
\@dottedtocline{2}{1.8em}{2.5em}{\ref{supp:contents:10}\quad Generation Prompt}{\pageref{supp:contents:10}}
\@dottedtocline{2}{1.8em}{2.5em}{\ref{supp:contents:11}\quad Quality Filtering and Difficulty-Aware Composition}{\pageref{supp:contents:11}}
\@dottedtocline{2}{1.8em}{2.5em}{\ref{supp:contents:12}\quad Complete Construction Example}{\pageref{supp:contents:12}}
\@dottedtocline{2}{1.8em}{2.5em}{\ref{supp:contents:13}\quad Attribute Example}{\pageref{supp:contents:13}}
\@dottedtocline{1}{0pt}{1.8em}{\bfseries\ref{app:vcr}\quad Frozen-Proxy VCR Scoring}{\pageref{app:vcr}}
\@dottedtocline{1}{0pt}{1.8em}{\bfseries\ref{app:agc}\quad AGC Derivation and Implementation}{\pageref{app:agc}}
\@dottedtocline{2}{1.8em}{2.5em}{\ref{supp:contents:16}\quad Attention Extraction and Masking}{\pageref{supp:contents:16}}
\@dottedtocline{2}{1.8em}{2.5em}{\ref{supp:contents:17}\quad Signed Calibration Objective}{\pageref{supp:contents:17}}
\@dottedtocline{2}{1.8em}{2.5em}{\ref{supp:contents:18}\quad Gradient Interpretation}{\pageref{supp:contents:18}}
\@dottedtocline{2}{1.8em}{2.5em}{\ref{supp:contents:19}\quad Memory Complexity and Implementation}{\pageref{supp:contents:19}}
\@dottedtocline{1}{0pt}{1.8em}{\bfseries\ref{app:evaluation}\quad Evaluation Benchmarks and Protocols}{\pageref{app:evaluation}}
\@dottedtocline{1}{0pt}{1.8em}{\bfseries\ref{app:caption_length}\quad Caption Length and Reliability}{\pageref{app:caption_length}}
\makeatother
\endgroup

\section{Qualitative Case Studies and Attribute-Level Analysis}
\label{app:cases}

\begin{figure}[H]
\centering
\includegraphics[width=\linewidth,height=0.88\textheight,keepaspectratio]{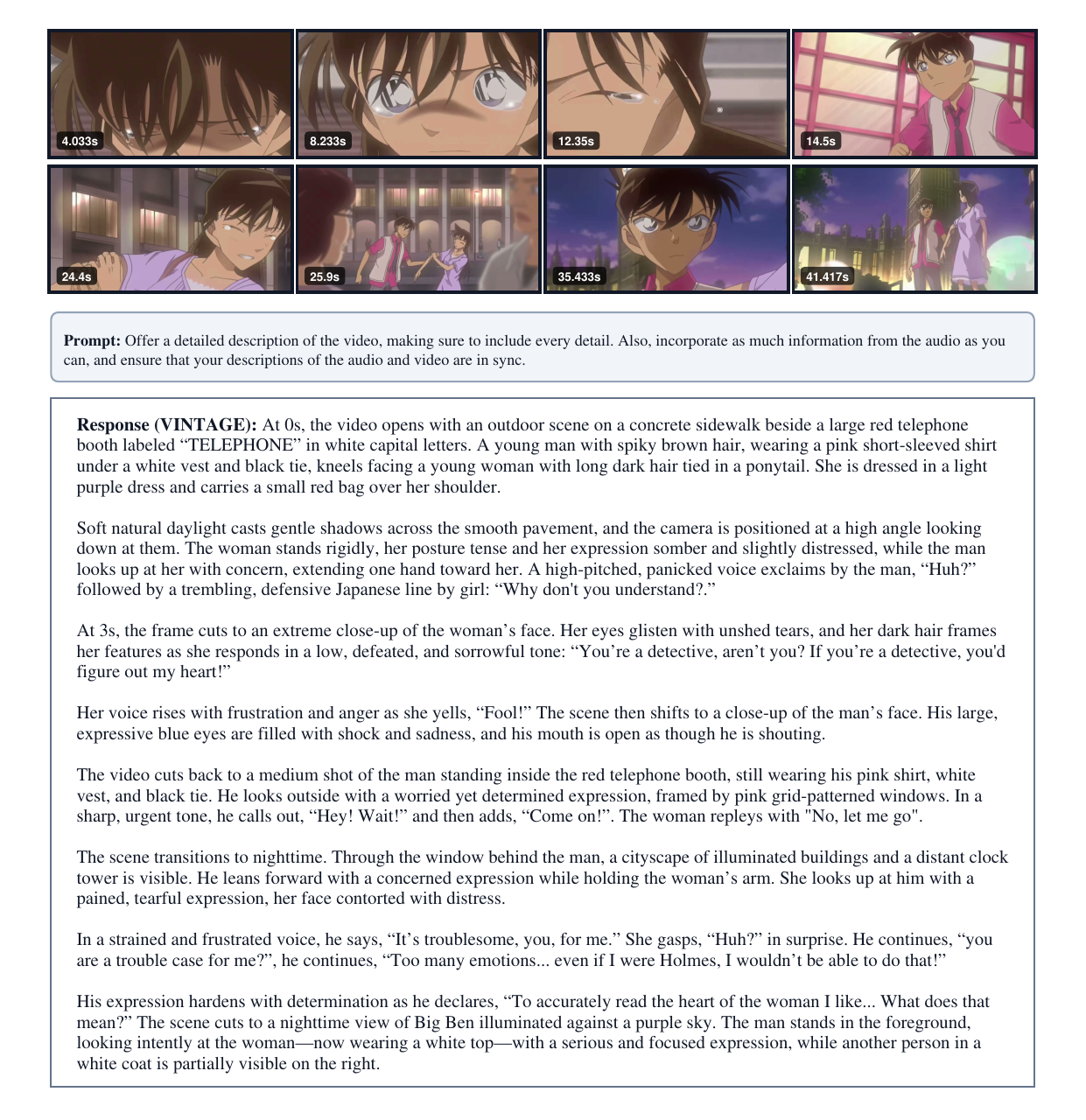}
\caption{Conan confession case.  The source video contains Japanese-only
dialogue and no subtitles.}
\label{fig:case_conan}
\end{figure}

\begin{figure}[H]
\centering
\includegraphics[width=\linewidth,height=0.88\textheight,keepaspectratio]{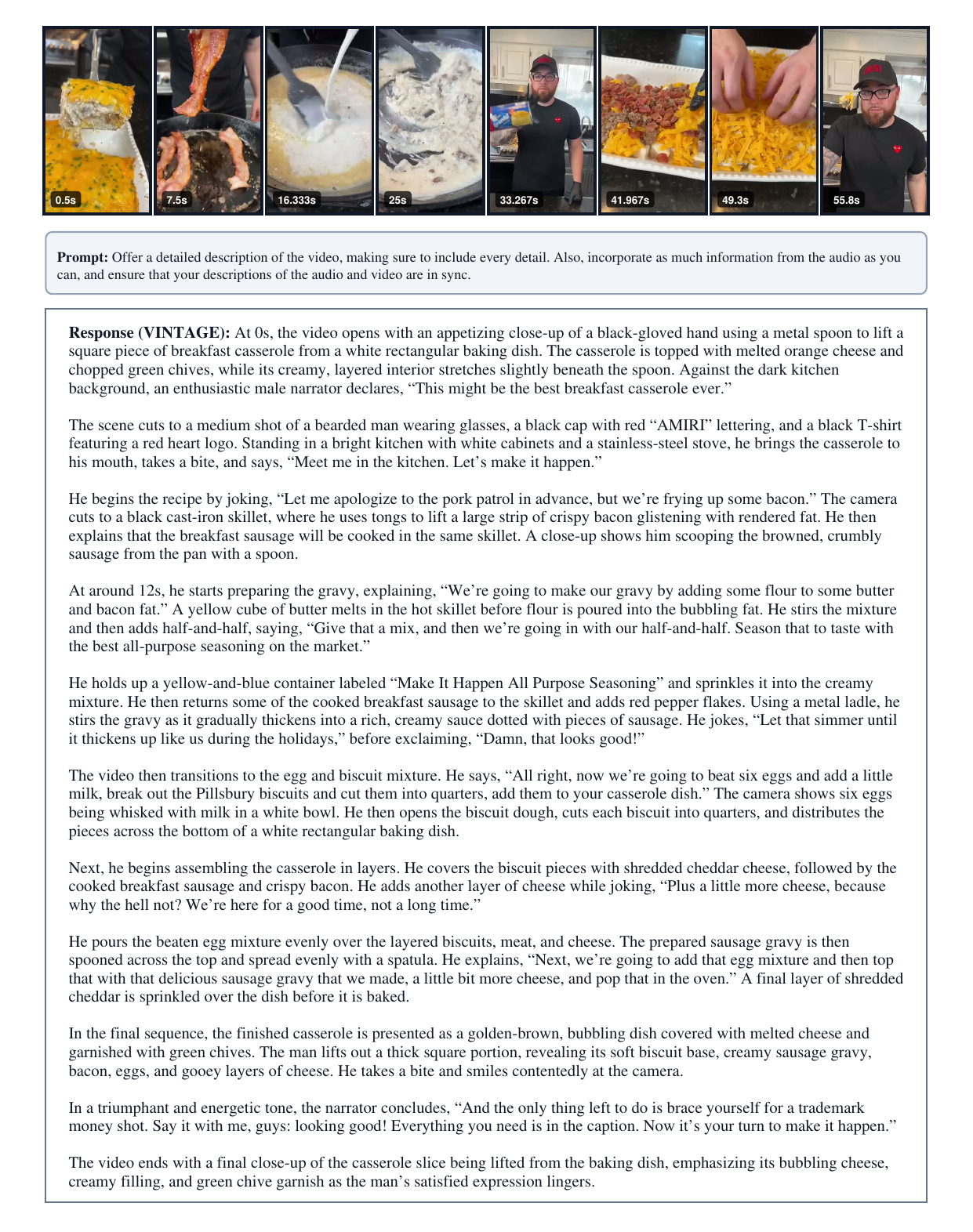}
\caption{Video-SALMONN2-425 breakfast-casserole case.}
\label{fig:case_video425}
\end{figure}

\begin{figure}[H]
\centering
\includegraphics[width=\linewidth,height=0.88\textheight,keepaspectratio]{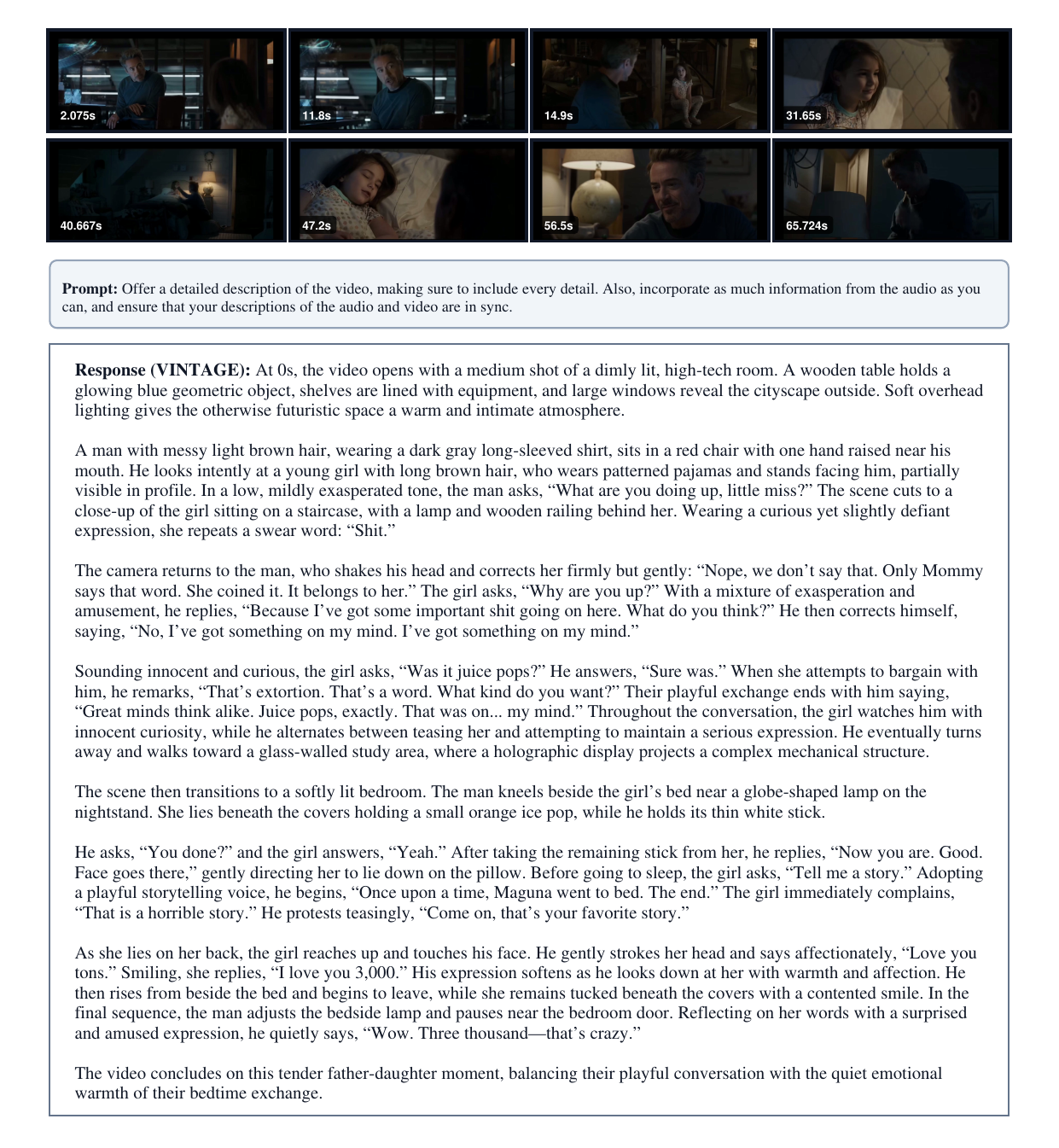}
\caption{Iron Man ``I love you 3,000'' case.}
\label{fig:case_ironman}
\end{figure}

Figures~\ref{fig:case_conan}--\ref{fig:case_ironman} show three
representative audiovisual inputs.  Each figure reports eight
temporally ordered frames, the common captioning prompt, and the
VINTAGE response. The analysis following the three
cases discusses the attribute-level evidence preserved in each caption.

\clearpage
\clearpage

\clearpage

\FloatBarrier

\subsection{Attribute-Level Evidence Recoverability}
\label{app:case_analysis}

The three cases expose complementary challenges in long-form
omni-modal captioning.  Our analysis follows the same eight-attribute
schema used by VCR: scene, characters, objects, actions, narrative
elements, speech, camera, and emotions.  Rather than treating each
caption as an undifferentiated description, we examine whether
fine-grained visual, auditory, temporal, and affective evidence remains
recoverable from the generated text.  Table~\ref{tab:case_summary}
summarizes the primary challenge and the most salient evidence types
in each example.

\begin{table}[H]
\centering
\small
\setlength{\tabcolsep}{5pt}
\renewcommand{\arraystretch}{1.12}
\begin{tabular}{p{0.20\linewidth} p{0.32\linewidth} p{0.38\linewidth}}
\toprule
\textbf{Case} &
\textbf{Primary challenge} &
\textbf{Salient VCR attributes} \\
\midrule
Conan confession &
Cross-lingual speech understanding and speaker-grounded affect &
Characters, narrative elements, speech, camera, and emotions \\
Video-SALMONN2-425 &
Fine-grained procedural ordering and audiovisual event binding &
Objects, actions, narrative elements, speech, and camera \\
Iron Man &
Long-horizon dialogue preservation across scene transitions &
Scene, characters, objects, narrative elements, speech, and emotions \\
\bottomrule
\end{tabular}
\caption{Complementary challenges and salient attribute-level evidence
illustrated by the three qualitative cases.}
\label{tab:case_summary}
\end{table}

\paragraph{Cross-lingual speech grounding.}
The Conan confession case contains Japanese-only dialogue without
subtitles, making the audio track essential for recovering the
interaction.  VINTAGE preserves the central semantic structure of the
exchange: the woman challenges the detective to infer her feelings,
and the man later invokes Holmes while explaining the difficulty of
reading the heart of the woman he likes.  These utterances are grounded
in the visible progression from her tearful confrontation to his
pursuit and their nighttime exchange near Big Ben.  The resulting
caption therefore integrates speech with speaker identity, physical
interaction, camera framing, and emotional progression instead of
presenting the dialogue as an isolated transcript.

\paragraph{Fine-grained procedural binding.}
Video-SALMONN2-425 contains rapid cuts between ingredients, cooking
operations, and spoken instructions.  Several details, including flour,
half-and-half, seasoning, and red pepper flakes, are difficult to
identify reliably from appearance alone.  VINTAGE uses the narration to
resolve these ingredients and binds them to the corresponding visible
actions.  Notably, it also resolves a fine-grained appearance cue: the
host wears a black cap with red ``AMIRI'' lettering, whereas the
provided Video-SALMONN2 reference caption mentions only a black cap
with red text and does not identify the brand.  VINTAGE further
preserves the procedure in order: frying bacon,
cooking sausage, preparing the gravy, whisking the eggs, quartering the
biscuits, assembling the layers, adding the egg mixture and gravy, and
presenting the baked casserole.  This case illustrates the preservation
of object-level details and their temporal relationships rather than a
coarse summary of the finished dish.

\paragraph{Long-horizon dialogue and affect preservation.}
The Iron Man case combines a visually dense technical environment,
extended multi-turn dialogue, and a transition from the workshop to
the bedroom.  VINTAGE retains conversational details from the earlier
scene, including the correction of the swear word, the juice-pop
exchange, and the associated character reactions.  It then maintains
the narrative continuity through the bedroom sequence, the playful
bedtime story, and the final exchange of ``Love you tons'' and ``I love
you 3,000.''  Preserving these callbacks and their correct speakers is
important because the emotional meaning of the closing utterance
depends on dialogue introduced substantially earlier in the caption.
The example thus reflects long-range preservation of sparse acoustic
evidence amid dense visual and textual context.

\paragraph{Overall observation.}
Together, the cases illustrate two properties targeted by VINTAGE.
First, fine-grained evidence distributed across multiple attributes
remains recoverable from the generated captions, supporting questions
about entities, objects, speaker identity, event order, and emotional
state.  Second, auditory evidence is temporally and semantically bound
to visible speakers, objects, and actions rather than appended as an
independent audio summary.  These examples are intended as qualitative
illustrations of the evidence-preservation behavior encouraged by VCR
and AGC; the quantitative comparisons and component-level evidence are
provided by the benchmark results and ablations in the main paper.

\section{End-to-End VCR--AGC Training Algorithm}
\label{app:algorithm}

Algorithm~\ref{alg:vintage} specifies the complete post-training loop.
MCQs are constructed offline and remain fixed during RL.  At the
beginning of each rollout phase, the current policy is snapshotted as
\(\pi_{\theta_{\mathrm{old}}}\).  That policy generates \(G\) captions
per prompt and supplies both old token log-probabilities and the
stop-gradient attention anchors.  A frozen, media-blind proxy then
answers all \(K\) questions from the caption alone.  The same
group-relative advantage supervises the GRPO policy term and the AGC
term.

\begin{algorithm}[H]
\caption{VINTAGE post-training with VCR and AGC}
\label{alg:vintage}
\small
\begin{algorithmic}[1]
\REQUIRE Training set
\(\mathcal{D}=\{(x_n,V_n,A_n,Q_n)\}\), where
\(Q_n=\{(q_{n,k},a_{n,k})\}_{k=1}^{K}\);
SFT policy \(\pi_\theta\); frozen text-only proxy \(\phi\);
prompt batch \(B\); rollouts \(G\); prompt minibatch \(M\);
actor epochs \(E\); reward scale \(\alpha\); length weight \(\beta\);
AGC weight \(\lambda\).
\FOR{rollout phase \(h=1,\ldots,H\)}
  \STATE Sample \(B\) prompts
  \(\mathcal{B}\subset\mathcal{D}\) and freeze
  \(\theta_{\mathrm{old}}\leftarrow\theta\).
  \FOR{each \((x_n,V_n,A_n,Q_n)\in\mathcal{B}\)}
    \FOR{\(g=1,\ldots,G\)}
      \STATE Sample caption
      \(y_{n,g}\sim\pi_{\theta_{\mathrm{old}}}(\cdot\mid x_n,V_n,A_n)\).
      \FOR{\(k=1,\ldots,K\)}
        \STATE Append option E (``insufficient information'') to
        \(q_{n,k}\).
        \STATE Obtain
        \(\hat a_{n,g,k}\leftarrow\phi(q_{n,k}\mid y_{n,g})\)
        using the caption as the only evidence.
      \ENDFOR
      \STATE Compute
      \(R_{n,g}\leftarrow
      \frac{\alpha}{K}\sum_{k=1}^{K}
      \mathbf{1}[\hat a_{n,g,k}=a_{n,k}]
      -\beta p_{\mathrm{len}}(y_{n,g})\).
      \STATE Under no gradient, compute old token log-probabilities and
      final-layer, head-averaged attention anchors
      \(q_{n,g,t}\leftarrow
      \sg(p_{\theta_{\mathrm{old}}}^{n,g,t})\)
      for every valid response position \(t\).
    \ENDFOR
    \STATE Mean-center within the rollout group:
    \(A_{n,g}\leftarrow R_{n,g}-G^{-1}\sum_{j=1}^{G}R_{n,j}\).
  \ENDFOR
  \FOR{\(e=1,\ldots,E\)}
    \STATE Partition the \(B\) prompts into \(B/M\) prompt minibatches.
    \FOR{each prompt minibatch \(\mathcal{M}\)}
      \STATE Recompute current token log-probabilities and
      \(p_\theta^{n,g,t}\) for all \(M G\) sequences in \(\mathcal{M}\).
      \STATE Form token ratios
      \(\rho_{n,g,t}=
      \pi_\theta(y_{n,g,t}\mid z_{n,g,t})/
      \pi_{\theta_{\mathrm{old}}}(y_{n,g,t}\mid z_{n,g,t})\).
      \STATE Compute the asymmetric, dual-clipped GRPO loss
      \(\mathcal{L}_{\mathrm{GRPO}}^{\mathrm{VCR}}\)
      over valid response tokens.
      \STATE Compute
      \(\mathcal{L}_{\mathrm{AGC}}=
      \operatorname{mean}_{n,g,t}
      [A_{n,g}\JSD(p_\theta^{n,g,t}\Vert q_{n,g,t})]\).
      \STATE Update
      \(\theta\leftarrow
      \operatorname{OptimizerStep}
      (\mathcal{L}_{\mathrm{GRPO}}^{\mathrm{VCR}}
      +\lambda\mathcal{L}_{\mathrm{AGC}})\).
    \ENDFOR
  \ENDFOR
\ENDFOR
\RETURN Post-trained policy \(\pi_\theta\).
\end{algorithmic}
\end{algorithm}

\paragraph{Key batch parameters.}
We use a rollout batch of \(B=28\) prompts, \(G=4\) rollouts per
prompt, an actor minibatch of \(M=7\) prompts, and \(E=1\) actor epoch.
Each rollout phase therefore generates \(28\times4=112\) sequences and
divides them into \(28/7=4\) actor minibatches, each containing
\(7\times4=28\) sequences.

\paragraph{Four policy updates and AGC.}
The four actor minibatches produce four sequential policy updates, and
AGC is computed at every update by comparing the current attention with
the fixed old-policy attention recorded during rollout.  At the first
update, \(\pi_\theta=\pi_{\mathrm{old}}\), so the two attention
distributions are equal, their JSD is zero, and AGC contributes neither
loss nor gradient.  The first update is therefore driven by GRPO.  Once
it changes \(\theta\), the remaining three minibatches compare the
updated current policy against the same fixed old policy, allowing AGC
to become nonzero.  Since \(E=1\), each sequence is used in exactly one
actor update.

\FloatBarrier

\section{SFT and RL Training Configuration}
\label{app:training}

\subsection{Supervised Fine-Tuning}
\label{supp:contents:5}

\begin{table}[H]
\centering
\small
\setlength{\tabcolsep}{5pt}
\begin{tabular}{p{0.24\textwidth}p{0.70\textwidth}}
\toprule
Item & Configuration \\
\midrule
Initialization & Qwen2.5-Omni-3B~\cite{qwen25omni} \\
Training data & 158,312 audiovisual caption examples; one epoch \\
Fine-tuning scope & Full-parameter SFT (no LoRA) of the LLM/Thinker,
LM head, visual merger, and audio projector \\
Frozen modules & Visual and audio encoders, Talker, and Token2Wav;
audio generation disabled \\
Optimizer & AdamW; \(\beta_1=0.9\), \(\beta_2=0.999\);
weight decay \(0.1\); maximum gradient norm \(1.0\) \\
Learning rate & \(2\times10^{-5}\); cosine schedule; warmup ratio \(0.05\) \\
Batching & Global batch size 128; per-device batch size 1;
gradient accumulation steps 16 \\
Sequence length & Maximum 16,384 tokens \\
Video sampling & 2 FPS; 4--64 frames; at most 401,408 pixels per frame;
total pixel budget 20,070,400 \\
Audio / output & Use the video's audio stream; text-only model response \\
Precision and memory & BF16; gradient checkpointing; FlashAttention;
Liger kernels; DeepSpeed ZeRO-2 \\
Randomness & Model and data seeds 42 \\
Hardware & 8 NVIDIA H800 GPUs \\
\bottomrule
\end{tabular}
\caption{Supervised fine-tuning configuration.}
\label{tab:sft_config}
\end{table}

\subsection{Reinforcement Learning}
\label{supp:contents:6}

\begin{table}[H]
\centering
\small
\setlength{\tabcolsep}{5pt}
\begin{tabular}{p{0.24\textwidth}p{0.70\textwidth}}
\toprule
Item & Configuration \\
\midrule
Initialization & SFT-initialized Qwen2.5-Omni-3B \\
Training data and duration & 36K training clips; 320 GRPO steps \\
Hardware & 8 H800 GPUs per run (7 for policy training and 1 for the reward proxy) \\
Rollout and actor batch & \(B=28\) prompts; \(G=4\) rollouts per prompt;
\(M=7\) prompts per actor minibatch; \(E=1\) actor epoch;
microbatch size 1 \\
Policy optimizer & AdamW; learning rate \(1\times10^{-6}\);
\(\beta_1=0.9\), \(\beta_2=0.999\); weight decay \(0.01\);
constant schedule; no warmup; maximum gradient norm \(1.0\) \\
GRPO variant & Group mean-centering without variance normalization;
KL coefficient 0; valid-response-token averaging \\
Ratio clipping & Lower clip 0.2; upper clip 0.3; dual-clip constant 3 \\
Prompt and response lengths & Maximum prompt length 2,048;
maximum response length \(L_{\max}=2{,}600\) tokens \\
Video / audio preprocessing & 2 FPS; minimum and maximum visual pixel budgets
65,536 and 200,704; 10,000-token context budget reserved for the
audio representation \\
Reward proxy & Frozen Qwen3-8B; text only; all \(K=10\) MCQs;
temperature 0.6; top-\(p=1\); maximum 128 new tokens; one sample \\
VCR and length control & \(\alpha=2\), \(\beta=0.3\),
\(L_{\mathrm{start}}=2{,}088\), \(L_{\max}=2{,}600\) \\
AGC & \(\lambda_{\mathrm{AGC}}=5\); final decoder layer;
head-averaged causal attention; valid response query positions \\
Parallelism and precision & FSDP full sharding; BF16 parameters;
FP32 reductions and buffers; frozen vision tower; gradient checkpointing \\
Random seeds & Run-level seeds 1 and 42; in the reported main run,
both data shuffling and vLLM rollout sampling use seed 1 \\
\bottomrule
\end{tabular}
\caption{Reinforcement-learning configuration for the reported main
VINTAGE run.}
\label{tab:rl_config}
\end{table}

\FloatBarrier

\subsection{Training Efficiency}
\label{app:training_efficiency}

Each training step comprises one rollout phase and four policy updates
(Appendix~\ref{app:algorithm}). The proxy answers ten MCQs for each of the 112
rollout captions, yielding 1,120 caption--question pairs per step. With batched vLLM inference, proxy
scoring accounts for 1.6\% of the average step time reported in
Section~\ref{sec:experimental_setup}. The additional time for AGC
relative to VCR-only training accounts for 25.1\% of the full step time.
Peak memory usage reaches 79.1~GiB per policy GPU.

At the measured average step time, we estimate that a 320-step run takes
69.4 hours, or approximately 555 GPU-hours across all eight GPUs.
This estimate excludes offline MCQ construction.

\section{Attribute-Level MCQ Construction}
\label{app:mcq}

\subsection{Attribute Schema and Input}
\label{supp:contents:9}

The upstream annotation pipeline first converts each audiovisual clip
into a caption and eight attribute-specific annotations.  The MCQ
construction call jointly gives Gemini-3.1-Pro the original video with
its audio track and the resulting structured JSON record
\[
\{\texttt{caption},\texttt{attrs},\texttt{attr\_keys}\}.
\]
The source media supplies instance-specific audiovisual context, while
the caption and attribute annotations define the evidence rubric and
constrain the correct answers.  The eight keys are \texttt{scene}, \texttt{characters}, \texttt{objects},
\texttt{actions}, \texttt{narrative\_elements}, \texttt{speech},
\texttt{camera}, and \texttt{emotions}.  Together they cover spatial
context, entities, object details, behavior, temporal progression,
spoken and non-speech audio, cinematography, and affective evidence.
The generator produces \(K=10\) fixed-answer questions, each with four
options and a \texttt{source} field identifying its primary attribute.
All eight keys must be covered, while the two additional questions may
reuse an attribute but must test different evidence.
The \texttt{source} field is construction-time metadata used for
coverage checks and targeted regeneration; the final conversion keeps
the question--answer pairs consumed by the reward service.

\subsection{Generation Prompt}
\label{supp:contents:10}

The following is the system prompt used by the MCQ construction script.
The source video, including its audio track, is attached as multimodal
input, and the user message appends the serialized annotation record after the sentence
``Here is the video description sample in JSON:''.

\begin{lstlisting}[caption={System prompt for generating ten
attribute-grounded MCQs.},label={lst:mcq_prompt}]
You are given a source video with its audio track, together with a
long-video description sample in JSON format.
Generate exactly 10 multiple-choice QA pairs using the source audiovisual
content and the provided annotations.

The input contains:
- the source video and its audio track
- "caption": the overall description of the video
- "attrs": a dictionary of attribute descriptions
- "attr_keys": a list of available attribute keys

Rules:
1. Include exactly one global question based on the overall caption.
2. Cover every key in attr_keys at least once; use the remaining questions for
   distinct evidence points from existing attributes.
3. Every answer must be supported by the supplied audiovisual content and
   annotations. Treat the annotations as the primary evidence rubric, use
   the media for instance-specific context, and use no outside knowledge.
   Avoid near-duplicates.
4. Each question must have exactly one correct option and four options:
A, B, C, D.
5. Distractors must be plausible and grounded in other details from the
   source media, supplied caption, or attributes whenever possible.
6. The "source" field must be exactly one value from attr_keys and must
   identify the question's primary attribute.
7. Do not ask about file names, video paths, JSON structure, attr_keys, or
   metadata fields.

Output requirements:

Return RAW JSON ONLY.
Do NOT use markdown.
Do NOT use code fences.
Do NOT include explanation.
Output must be valid JSON parseable by json.loads().

The response MUST exactly match this schema:

{
  "qa": [
    {
      "question": "Question sentence?\n   - A) option A\n   - B) option B\n   - C) option C\n   - D) option D",
      "answer": "A|B|C|D",
      "source": "<one attr key>"
    }
  ]
}

Formatting requirements for each question string:

- First line contains ONLY the question.
- Then exactly four lines:
   - A) ...
   - B) ...
   - C) ...
   - D) ...

- No blank lines.
- Keep option order A->D.
- For every item, "answer" must be one uppercase letter only: A, B, C, or D.
- Return exactly 10 qa items.
\end{lstlisting}

The Gemini-3.1-Pro construction call uses deterministic decoding
(temperature 0, top-\(p=1\), and at most 4,096 completion tokens) and
retries a failed sample up to eight times.

\subsection{Quality Filtering and Difficulty-Aware Composition}
\label{supp:contents:11}

Generation is followed by five stages that separate structural
validity, semantic quality, proxy answerability, and empirical
difficulty.

\paragraph{1. Structural validation and answer balancing.}
The parser removes an optional code fence and requires valid JSON,
exactly ten items, A--D gold labels, valid \texttt{source} keys, full
eight-attribute coverage, and a five-line question format.  Let
\(n_\ell\) be the number of correct answers at position
\(\ell\in\{A,B,C,D\}\).  We monitor
\[
b=1-\frac{\max_\ell n_\ell}{10}.
\]
If \(b<0.5\), option positions are permuted together with their answer
labels until the concentration is reduced.  This operation changes
neither question content nor correctness.

\paragraph{2. Joint semantic review and targeted regeneration.}
Gemini-3.1-Pro reviews the ten questions together along three axes:
\emph{correctness} (\texttt{correct}, \texttt{incorrect}, or
\texttt{unsupported}), \emph{ambiguity} (\texttt{unambiguous},
\texttt{multiple\_correct}, \texttt{requires\_off\_caption}, or
\texttt{subjective}), and \emph{distractor quality}
(\texttt{high}, \texttt{medium}, or \texttt{low}).  A question passes
only when its answer is supported, it is unambiguous, and its
distractors have medium or high quality.  A failed question is replaced
using its original \texttt{source} attribute and the review reason,
while accepted questions are retained.  The revised set is checked
again; a sample is discarded if the retry budget is exhausted.

\paragraph{3. Proxy answerability and counterfactual filtering.}
We first give the frozen Qwen3-8B proxy the ground-truth all-attribute
caption and reject the sample if it answers any question incorrectly.
We then withhold the caption and replace any question the proxy still
answers correctly. Each replacement must pass the structural and
semantic checks above.

\paragraph{4. Empirical difficulty assessment.}
For the remaining samples, the proxy answers the questions using a
caption generated by the SFT policy, matching the evidence available
during RL.  The sample accuracy \(a\) defines four empirical bands:
\[
\text{easy}:a\geq0.9,\quad
\text{medium}:0.6\leq a<0.9,\quad
\text{medium-hard}:0.4\leq a<0.6,\quad
\text{hard}:a<0.4.
\]
Low-accuracy cases are additionally checked with Gemini-3.1-Pro on the
same SFT caption to distinguish genuinely missing evidence from a
proxy-specific failure.

\paragraph{5. Training-set composition.}
Samples with no useful reward variation, such as those answered
perfectly by the proxy, are removed.  Cases whose SFT captions do not
contain sufficient evidence even for the stronger verifier are also
excluded, while proxy-limited cases are reviewed separately.  The
remaining examples are bucketed by empirical accuracy and sampled with
medium and medium-hard cases as the main training signal.  Thus the
quality review establishes whether an MCQ set is valid, whereas the
accuracy bands control how valid sets are used during RL.

\begin{table}[H]
\centering
\small
\setlength{\tabcolsep}{4pt}
\begin{tabular}{p{0.21\columnwidth}p{0.32\columnwidth}p{0.36\columnwidth}}
\toprule
Stage & Evidence supplied & Failure action \\
\midrule
Structure & Generated JSON & Parse/retry; rebalance answer positions \\
Semantic review & Caption, annotations, ten MCQs & Regenerate the failed source attribute \\
GT answerability & Ground-truth caption & Reject proxy-incompatible sets \\
Counterfactual & No caption & Replace prior-answerable questions \\
Difficulty & SFT-generated caption & Bucket, adjudicate, and compose training data \\
\bottomrule
\end{tabular}
\caption{MCQ quality-control and difficulty-assessment pipeline.}
\label{tab:mcq_qc}
\end{table}

\subsection{Complete Construction Example}
\label{supp:contents:12}

We next show a complete ten-question construction example from a
roughly 30-second wildlife clip depicting a lion confronting a
crocodile at a riverbank.  Each item includes the primary audited
attribute in its \texttt{source} field.  The example covers all eight
attributes; \texttt{narrative\_elements} and \texttt{characters} are
reused for distinct temporal and relational evidence.

\begin{lstlisting}[caption={Complete ten-question construction example.
The source labels give each question's primary audited attribute.},
label={lst:mcq_example}]
{
  "case": "lion--crocodile riverbank clip",
  "qa": [
    {
      "question": "What appears at the very end after the animal confrontation?\n   - A) A black screen with white Arabic text, a red arrow pointing down, and a YouTube subscribe button graphic\n   - B) The lion walking back into tall green grass as the narrator falls silent\n   - C) The crocodile disappearing underwater beside green reeds\n   - D) A close-up of murky river water with no text or graphics",
      "answer": "A",
      "source": "scene"
    },
    {
      "question": "Which description best matches the crocodile in the video?\n   - A) A golden-furred predator with a thick brown mane standing on the bank\n   - B) A scaly brownish-green crocodile lying partly submerged before lunging\n   - C) A deep male narrator with a calm and ominous tone\n   - D) A bird hidden in the reeds watching the fight",
      "answer": "B",
      "source": "characters"
    },
    {
      "question": "Which object is specifically part of the ending call-to-action rather than the riverbank setting?\n   - A) Tall green grass\n   - B) Murky river water\n   - C) Green reeds\n   - D) A YouTube subscribe button graphic",
      "answer": "D",
      "source": "objects"
    },
    {
      "question": "Which action is performed by the lion rather than the crocodile?\n   - A) Snapping its jaws repeatedly\n   - B) Thrashing in the water while attacking\n   - C) Roaring while holding its ground\n   - D) Slowly opening its mouth before emerging from the water",
      "answer": "C",
      "source": "actions"
    },
    {
      "question": "What happens at 16 seconds?\n   - A) The crocodile first begins to emerge from the water\n   - B) The narrator says, \"Today, the pride's protector has earned his keep,\" as the lion roars and the crocodile lunges again\n   - C) The lion first walks along the muddy river bank while the crocodile watches from the water\n   - D) The video cuts to the final black screen with Arabic text",
      "answer": "B",
      "source": "narrative_elements"
    },
    {
      "question": "Which quoted line is spoken by the narrator earlier in the video?\n   - A) \"Subscribe from here\"\n   - B) \"Today, the rulers of the land have fled\"\n   - C) \"Lord of the Isles don't fear the rulers of the land\"\n   - D) \"The crocodile has earned his keep\"",
      "answer": "C",
      "source": "speech"
    },
    {
      "question": "Which camera description fits the video?\n   - A) Only a single unmoving wide shot is used throughout\n   - B) The camera is handheld and shaky the entire time with no close-ups\n   - C) It stays in overhead aerial view from start to finish\n   - D) It uses a medium shot, cuts to close-up, zooms in, and later alternates between close-ups and wider shots",
      "answer": "D",
      "source": "camera"
    },
    {
      "question": "Which emotional contrast is emphasized in the confrontation?\n   - A) The lion is playful while the crocodile is relaxed\n   - B) The lion shows dominance and alertness while the crocodile shows aggression and menace\n   - C) The narrator sounds cheerful while both animals remain calm\n   - D) The crocodile appears fearful while the lion seems confused",
      "answer": "B",
      "source": "emotions"
    },
    {
      "question": "According to the narrative, what occurs around 13 seconds?\n   - A) The lion and crocodile are in a standoff, with the lion standing steadfast on the bank as the crocodile snaps its jaws repeatedly\n   - B) The narrator delivers the first line while the crocodile remains still underwater\n   - C) The final subscribe screen appears with Arabic text and a red arrow\n   - D) The crocodile first opens its mouth to reveal sharp teeth",
      "answer": "A",
      "source": "narrative_elements"
    },
    {
      "question": "Which pair correctly matches each character to its role or behavior?\n   - A) Lion: partially submerged attacker; Crocodile: pride's protector on the bank\n   - B) Lion: calm narrator; Crocodile: roaring defender\n   - C) Lion: pride's protector holding the bank; Crocodile: lurking in murky water before lunging\n   - D) Lion: ending graphic; Crocodile: red arrow pointing down",
      "answer": "C",
      "source": "characters"
    }
  ]
}
\end{lstlisting}

\subsection{Attribute Example}
\label{supp:contents:13}

The corresponding sanitized annotation record is shown below without
the generated questions.  It exposes the attribute keys and their
textual evidence while omitting internal video paths, server locations,
and other provenance metadata.

\begin{lstlisting}[caption={Attribute annotations for the lion--crocodile
construction example; no generated QA pairs are included.},
label={lst:lion_attributes}]
{
  "case": "lion--crocodile riverbank clip",
  "attr_keys": [
    "scene",
    "characters",
    "objects",
    "actions",
    "narrative_elements",
    "speech",
    "camera",
    "emotions"
  ],
  "attrs": {
    "scene": "The video unfolds on a sunlit muddy river bank surrounded by tall green grass and green reeds with earthy tones, where a confrontation between a lion and a crocodile takes place. It ends with a black screen displaying white Arabic text translating to 'Subscribe from here' followed by a red arrow pointing down and a YouTube subscribe button graphic.",
    "characters": "A muscular lion with a thick brown mane, the pride's protector, stands steadfast on the bank and faces the crocodile, while a scaly brownish-green crocodile lies partially submerged in the murky river water before lunging at the lion. A deep male narrator with a calm, authoritative, slow, deliberate, serious, and slightly ominous tone also features.",
    "objects": "The scene features a muddy river bank, murky river water, tall green grass, green reeds, a red arrow, and a YouTube subscribe button graphic.",
    "actions": "The lion walks along the muddy river bank, stands steadfast, holds its ground, and roars. The crocodile slowly opens its mouth, emerges from the water, moves forward, starts an aggressive lunge, snaps its jaws repeatedly, lunges again, and thrashes while attacking. Water splashes around the crocodile during its lunges and thrashing.",
    "narrative_elements": "At 0 s, a muscular lion with a thick brown mane walks along a muddy river bank while a scaly brownish-green crocodile lies partially submerged in the murky water, eyes fixed on the lion. The crocodile slowly opens its mouth to reveal rows of sharp teeth. At 2 s, the crocodile begins to emerge from the water. At 5 s, the crocodile starts an aggressive lunge, moving forward with its mouth wide open as water splashes around it. At 10 s, a deep male narrator with a calm authoritative tone says 'Lord of the Isles don't fear the rulers of the land.' At 12 s, the crocodile's lunge ends, and deep guttural growls from the lion and loud water splashes suggest a struggle. At 13 s, the lion faces the crocodile in a standoff, standing steadfast on the bank with a dominant posture as the crocodile snaps its jaws repeatedly. At 16 s, the narrator returns to say 'Today, the pride's protector has earned his keep,' and the lion roars in response to the crocodile's snaps. The crocodile lunges again, thrashing in the water as it attacks. At 30 s, the lion stands in shallow water confronting the crocodile, which remains in the water with its mouth open. The video concludes with a black screen showing white Arabic text translating to 'Subscribe from here' followed by a red arrow pointing down and a YouTube subscribe button graphic.",
    "speech": "A deep male narrator says, 'Lord of the Isles don't fear the rulers of the land. Today, the pride's protector has earned his keep.'",
    "camera": "Medium shot, cuts to close-up, zooms in, tight chaotic shot, shifts back to medium shot, alternates between close-ups and wider shots, steady camera.",
    "emotions": "The atmosphere is tense and slightly ominous from the start. The crocodile exhibits aggression and menace through its lunge, snarl, and growls. The lion radiates dominance, focus, tenseness, and alertness as it holds its ground. The narrator's calm, authoritative, serious tone adds to the ominous feel. The confrontation intensifies with raw power and tension, highlighting the lion's dominance and the crocodile's threat."
  }
}
\end{lstlisting}

\section{Frozen-Proxy VCR Scoring}
\label{app:vcr}

The reward service uses a frozen Qwen3-8B text-only proxy.  For every
rollout caption it evaluates all ten MCQs independently.  During RL, the proxy
receives no source video, audio, or reference annotation.  At
scoring time, the server shuffles only the original A--D options and
appends a fixed option E, ``Can not answer based on the given text,'' so
that missing evidence need not be guessed.
The implemented prompt is shown below.

\begin{lstlisting}[caption={Caption-only proxy prompt used by
VCR.},label={lst:vcr_prompt}]
System:
Follow the user instructions. Reply with only the requested JSON.

User:
Caption:
{caption}

Answer the question below based ONLY on the caption.
- First choose exactly one letter A/B/C/D/E.
- Then give a brief reason (under 15 words).
- Do NOT guess or use external knowledge.
- If the caption lacks relevant info, choose E.
- E means: "Can not answer based on the given text".
- Reply with ONLY: {"choice":"X","reason":"..."}

{question}
A) {option_A}
B) {option_B}
C) {option_C}
D) {option_D}
E) Can not answer based on the given text
\end{lstlisting}

The service decodes with temperature 0.6, top-\(p=1\), one output, and
at most 128 new tokens.  It first parses the response as JSON, then
searches for the first JSON object, and finally applies a restricted
regular expression for a \texttt{choice} in A--E.  An unparseable
response is marked invalid.  Only an exact A--D match with the gold
answer receives one point; E, an invalid response, and any other answer
receive zero.  If an input would exceed the proxy context allowance, it
is skipped and receives zero rather than being silently truncated.

For \(K=10\), the answerability score and final reward are
\begin{align}
R_{\mathrm{comp}}(y)
&=\frac{1}{K}\sum_{k=1}^{K}
\mathbf{1}[\phi(y,q_k)=a_k], \\
p_{\mathrm{len}}(y)
&=\min\!\left(1,\max\!\left(0,
\frac{|y|-L_{\mathrm{start}}}
{L_{\max}-L_{\mathrm{start}}}\right)\right),\\
R_{\mathrm{VCR}}(y)
&=\alpha R_{\mathrm{comp}}(y)-\beta p_{\mathrm{len}}(y),
\end{align}
where \(\alpha=2\), \(\beta=0.3\),
\(L_{\mathrm{start}}=2{,}088\), and \(L_{\max}=2{,}600\).
Thus the fixed-answer component is auditable question by question,
while the soft length term discourages increasing answerability by
unbounded verbosity.

\FloatBarrier

\section{AGC Derivation and Implementation}
\label{app:agc}

\subsection{Attention Extraction and Masking}
\label{supp:contents:16}

For rollout \(i\), generated response position \(t\), and attention head
\(h\), let \(e_{\theta,h}^{i,t,s}\) denote the final-layer attention
logit for causal prefix key \(s\).  After applying the model's causal
and padding masks, the implementation first normalizes within each head
and then averages the resulting attention probabilities:
\begin{equation}
\begin{aligned}
a_{\theta,h}^{i,t}(s)
&=
\frac{\exp(e_{\theta,h}^{i,t,s})}
{\sum_{u\in\mathcal{P}_{i,t}}\exp(e_{\theta,h}^{i,t,u})},\\
p_\theta^{i,t}(s)
&=\frac{1}{H}\sum_{h=1}^{H}a_{\theta,h}^{i,t}(s),
\quad s\in\mathcal{P}_{i,t},
\end{aligned}
\label{eq:supp_attention}
\end{equation}
where \(\mathcal{P}_{i,t}\) contains all non-padding positions in
\(z_{i,t}=(x,V,A,y_{i,<t})\).  Hence the keys can include prompt, video,
audio, and preceding response tokens, while the query positions are
restricted to valid response tokens.  Softmax and divergence
computation use FP32 for numerical stability.

The old attention distribution
\(q^{i,t}=\sg(p_{\theta_{\mathrm{old}}}^{i,t})\) is computed under
no-gradient mode and stored with the rollout.  During an actor update,
the current distribution \(p_\theta^{i,t}\) is recomputed with
gradients.  The implementation reconstructs response-query attention
at the final decoder layer rather than retaining a dense full-sequence
attention tensor.  This preserves the required \(T\times L\) response
query--prefix key structure, where \(T\) is response length and \(L\)
is total sequence length.

\subsection{Signed Calibration Objective}
\label{supp:contents:17}

With \(m^{i,t}=(p_\theta^{i,t}+q^{i,t})/2\), AGC uses
\begin{equation}
D_{i,t}^{\mathrm{JS}}
=\frac{1}{2}\mathrm{KL}(p_\theta^{i,t}\Vert m^{i,t})
+\frac{1}{2}\mathrm{KL}(q^{i,t}\Vert m^{i,t}),
\end{equation}
and averages over valid response positions:
\begin{equation}
\mathcal{L}_{\mathrm{AGC}}
=\mathbb{E}_{i,t}\left[A_iD_{i,t}^{\mathrm{JS}}\right].
\label{eq:supp_agc}
\end{equation}
Here
\(A_i=r_i-G^{-1}\sum_{j=1}^{G}r_j\) is the mean-centered VCR
advantage.  Since \(q^{i,t}\) is detached, only the current attention
distribution is updated.  For \(A_i>0\), minimizing the signed
divergence pulls \(p_\theta^{i,t}\) toward the fixed old-policy attention
associated with an above-group-average rollout.  For \(A_i<0\), it
pushes \(p_\theta^{i,t}\) away from the fixed attention pattern associated
with a below-group-average rollout.
The total actor objective is
\begin{equation}
\mathcal{L}_{\mathrm{actor}}
=\mathcal{L}_{\mathrm{GRPO}}^{\mathrm{VCR}}
+\lambda_{\mathrm{AGC}}\mathcal{L}_{\mathrm{AGC}}.
\end{equation}

\subsection{Gradient Interpretation}
\label{supp:contents:18}

Following the attention-policy viewpoint of RAL~\cite{li2026ral}, we
give the short derivation needed to expose the signed update.  For a
single response position, write \(p=p_\theta^{i,t}\), \(q=q^{i,t}\),
\(a_h=a_{\theta,h}^{i,t}\), and \(D=\JSD(p\Vert q)\).  Because \(q\)
is stop-gradient,
\begin{equation}
g_s
=\frac{\partial D}{\partial p_s}
=\frac{1}{2}\log\frac{2p_s}{p_s+q_s}.
\label{eq:jsd_prob_grad}
\end{equation}
For the logit \(e_{h,s}\) of head \(h\), the softmax Jacobian and
\(p=H^{-1}\sum_h a_h\) give the following multi-head gradient, ignoring
the \(\epsilon\)-clamp used solely for numerical stability:
\begin{equation}
\frac{\partial\mathcal{L}_{\mathrm{AGC}}}{\partial e_{h,s}}
=\frac{A_i}{H}a_{h,s}
\left(g_s-\sum_u a_{h,u}g_u\right).
\label{eq:agc_logit_grad}
\end{equation}
For a single attention policy (\(H=1\)), this reduces to
\(A_i p_s(g_s-\sum_u p_u g_u)\).

When \(A_i>0\), gradient descent minimizes the divergence from an
above-group-average rollout's attention pattern.  When \(A_i<0\), it
maximizes the divergence from a below-group-average pattern.  The
Jensen--Shannon objective value remains bounded by \(\log 2\).  If \(p=q\),
then every \(g_s=0\), explaining why
the AGC term of the first actor minibatch is zero, even though its GRPO
term can still update the policy.  Subsequent minibatches compare their
current attention against anchors from the same fixed rollout policy and
can therefore receive nonzero AGC gradients after the policy has moved.

\subsection{Memory Complexity and Implementation}
\label{supp:contents:19}

Restricting query rows to response positions avoids materializing the
unused prompt-query block of a full \(H\times L\times L\) attention
tensor.  The stored head-averaged old anchors and current distributions
each require \(O(TL)\) memory per sample.  Computing the differentiable
current distribution transiently materializes per-head response-query
scores of size \(O(HTL)\), which remains substantially smaller than the
\(O(HL^2)\) cost of full-sequence attention when \(T\ll L\).  The old
anchors are detached before storage, whereas the recomputed current
branch remains in the autograd graph so that
Eq.~\eqref{eq:supp_agc} can contribute parameter gradients.
The final decoder block is excluded from gradient checkpointing to
preserve the differentiable attention path used by AGC.

\FloatBarrier

\section{Evaluation Benchmarks and Protocols}
\label{app:evaluation}

Following ASID-Captioner~\cite{li2026asid}, we briefly describe the
benchmarks used to assess caption quality, caption-supported reasoning,
and audio reasoning.

\paragraph{VDC.}
VDC~\cite{chai2024auroracap} contains 1,027 videos with structured
annotations for five visual aspects: camera, short summary, background,
main object, and detailed description.  The benchmark targets
long-form, fine-grained visual captioning rather than a single coarse
summary.  Following the structured protocol of ASID-Captioner, we
generate an aspect-conditioned caption for each field.  GPT-5.4 then
evaluates the caption through the corresponding reference-derived
question--answer pairs.  For each aspect, we report answer accuracy and
the judge's 0--5 semantic-match score, together with their averages
across the five aspects.

\paragraph{UGC-VideoCap.}
UGC-VideoCap~\cite{wu2025ugc} contains 1,000 short-form TikTok videos,
each shorter than 60 seconds and selected to include at least five
seconds of meaningful audio.  It targets real-world audiovisual
captioning and provides visual-only, audio-only, and joint omni-modal
annotations.  Following the ASID evaluation organization used in our
experiments, GPT-5.4 compares each generated caption with its reference
and assigns 1--5 scores for visual content, audio content, and
descriptive detail.  Per-dimension scores are averaged over videos and
normalized to percentages; their mean gives the overall caption-quality
score, for which higher is better.

\paragraph{Video-SALMONN2.}
The Video-SALMONN2 test set~\cite{tang2025videosalmonn2} comprises 483
human-annotated videos spanning 14 domains.  The clips are 30--60
seconds long, with an average duration of 51 seconds, and each reference
caption is decomposed into manually refined atomic audiovisual events.
An automatic text judge compares each generated caption against the
reference events, labeling reference events as missing or incorrect and
identifying unsupported hallucinated events.  Incorrect and unsupported
events are combined into the hallucination rate.  Missing and
hallucination counts are normalized by the number of reference events,
and their sum gives the total error rate; lower is better.

\paragraph{WorldSense.}
WorldSense~\cite{hong2025worldsense} evaluates tightly coupled
audiovisual understanding using 1,662 synchronized videos grouped into
eight semantic domains and 67 fine-grained subcategories.  It provides 3,172
multiple-choice question--answer pairs spanning 26 perceptual and
reasoning tasks, with questions designed to require joint use of audio
and visual evidence.  In our caption-only protocol, GPT-5.4 is given the
generated caption together with each benchmark question and its answer
choices, but no media input.  We report multiple-choice QA accuracy over
all questions, measuring how effectively a caption preserves the
cross-modal, spatial, temporal, and acoustic evidence needed for
downstream reasoning.

\paragraph{Daily-Omni.}
Daily-Omni~\cite{zhou2025dailyomni} is an audiovisual multiple-choice QA
benchmark comprising 684 everyday videos and 1,197 question--answer
pairs across six task types.  Its questions probe audio--visual event
alignment, temporal ordering, causal reasoning, inference, comparison,
and contextual understanding.  We repurpose the benchmark for caption
evaluation: GPT-5.4 receives only the generated caption, the question,
and its answer choices, without access to the original video or audio.
Caption quality is measured by question-answering accuracy over the
complete benchmark, with higher accuracy indicating better preservation
of reasoning-relevant audiovisual evidence.

\paragraph{MMAU.}
MMAU~\cite{sakshi2024mmau} contains 10,000 multiple-choice audio
questions, divided into a 1,000-question test-mini split and a
9,000-question test split.  The items span speech, environmental sound,
and music and are organized into 27 distinct tasks: 16 reasoning tasks
and 11 information-extraction tasks.  Each item pairs an audio clip with
a natural-language question and answer options, which are provided
directly to the model.  Following the official protocol, predictions
are extracted through regular expressions and string matching, and
performance is reported as micro-averaged answer accuracy.

\paragraph{MMAR.}
MMAR~\cite{ma2025mmar} comprises 1,000 curated multiple-choice
audio-question-answer triplets collected from real-world Internet
videos.  It covers seven audio-domain configurations: sound, music,
speech, sound--music, sound--speech, music--speech, and
sound--music--speech.  Its tasks follow a four-level reasoning taxonomy,
ordered from concrete to abstract: signal, perception, semantic, and
cultural, with 16 finer-grained subcategories; every item also includes
a chain-of-thought rationale.  We provide the audio, question, and
candidate choices directly to the model and report classification
accuracy, determining correctness by extracting the final answer and
matching it against the ground-truth option.

\FloatBarrier

\section{Caption Length and Reliability}
\label{app:caption_length}

\begin{table}[H]
\centering
\small
\setlength{\tabcolsep}{12pt}
\begin{tabular}{lr}
\toprule
\textbf{Model} & \textbf{Mean caption length (tokens)} \\
\midrule
ASID-Captioner-7B & 833.86 \\
Gemini-3.0-Pro & 889.40 \\
AVoCaDO-7B & 974.21 \\
VINTAGE-3B & 931.15 \\
\bottomrule
\end{tabular}
\caption{Average caption lengths on Video-SALMONN2, measured using each
model's own tokenizer.}
\label{tab:caption_length}
\end{table}

Hallucination errors should be considered jointly with output length and
information omissions: conservative captions may contain fewer unsupported
statements while leaving out fine-grained audiovisual details.
Table~\ref{tab:caption_length} provides the corresponding output-length
statistics. Compared with ASID-Captioner-7B, VINTAGE reduces
missing-information error from 21.80 to 16.66 and total error from 34.61
to 32.96, despite a higher hallucination error. This reflects our
objective of preserving richer audiovisual evidence while controlling
unsupported elaboration. Although VCR does not directly penalize every
unsupported claim, attribute-level MCQ filtering, length control, and
AGC are designed to focus generation on verifiable audiovisual evidence.
In particular, the length penalty discourages excessive verbosity rather
than rewarding longer captions by itself.

\end{document}